\documentclass{article}

\usepackage{microtype}
\usepackage{graphicx}
\usepackage{subcaption}
\usepackage{booktabs}
\usepackage{multirow}
\usepackage{tabularx}
\usepackage{makecell}
\usepackage{enumitem}

\usepackage[hyperfootnotes=false]{hyperref}

\usepackage[preprint]{icml2027}
\ifdefined\ispreprint
  \usepackage{etoolbox}
  \makeatletter
  \gdef\icmlcorrespondingauthor@text{Yao~Mu and Xinping~Guan}
  \patchcmd{\printAffiliationsAndNotice}{Correspondence to:}%
    {\newline\textsuperscript{*}These authors contributed equally and share first authorship.%
     \newline\textsuperscript{\ensuremath{\dagger}}Corresponding authors:}{}{}
  \makeatother
\fi
\hypersetup{pdfsubject={Preliminary technical report on humanoid manipulation}}
\usepackage{amsmath}
\usepackage{amssymb}
\usepackage{mathtools}
\usepackage{amsthm}

\usepackage[capitalize,noabbrev]{cleveref}

\setlist[itemize]{leftmargin=1.3em, itemsep=1.5pt, topsep=2.5pt, parsep=0pt}
\setlist[enumerate]{leftmargin=1.5em, itemsep=1.5pt, topsep=2.5pt, parsep=0pt}

\icmltitlerunning{Human, Meta-Human, Humanoid: Whole-Body Manipulation from Third-Person Video}

\begin{document}

\twocolumn[
  \icmltitle{Human, Meta-Human, Humanoid: One Small Step Toward Scaling\texorpdfstring{\\}{ }Whole-Body Dexterous Humanoid Data from Third-Person Videos}

  \icmlsetsymbol{equal}{*}
  \icmlsetsymbol{corr}{\ensuremath{\dagger}}
  \begin{icmlauthorlist}
    \icmlauthor{Weijie Shen}{sjtu,mt,equal}
    \icmlauthor{Yitian Liu}{sjtu,equal}
    \icmlauthor{Zhixuan Liang}{hku}
    \icmlauthor{Yiming Meng}{sjtu}
    \icmlauthor{Yusen Qin}{dr}\\
    \icmlauthor{Yichao Yan}{sjtu}
    \icmlauthor{XiaoKang Yang}{sjtu}
    \icmlauthor{Feng Yang}{mt}
    \icmlauthor{Lei Xu}{sjtu}
    \icmlauthor{Xinping Guan}{sjtu,corr}
    \icmlauthor{Yao Mu}{sjtu,corr}
  \end{icmlauthorlist}

  \icmlaffiliation{sjtu}{Shanghai Jiao Tong University\quad}
  \icmlaffiliation{mt}{Moore~Threads\newline}
  \icmlaffiliation{hku}{The~University~of~Hong~Kong\quad}
  \icmlaffiliation{dr}{D-Robotics}

  \icmlkeywords{Humanoid Robots, Dexterous Manipulation, Whole-Body Control, 4D Human-Object Reconstruction, Motion Retargeting, Differentiable World Models, Technical Report}

  \vskip 0.25in
]

\printAffiliationsAndNotice{\raggedright}

\begin{abstract}
Everyday activities offer a rich source of whole-body manipulation demonstrations for humanoid robots. A single third-person camera can capture how people coordinate their hands, shift their weight, and navigate obstacles as they manipulate objects. What would it take to turn these everyday observations into physically executable humanoid demonstrations? We present \textbf{Human, Meta-Human, Humanoid}, a three-stage framework for monocular video. First, \emph{Agent-Guided 4D Reconstruction} (A4R) fits human and object motion using contact intervals identified by multimodal agents. Within each stable hold, a shared object-relative wrist pose lets clear frames constrain blurred or occluded ones. Second, \emph{Contact-Guided Whole-Body Retargeting} (CWBR) maps contact regions to robot wrist targets and optimizes posture and foot placement for balance and clearance. Finally, \emph{Differentiable World-Model Control} (DWMC) trains residual policies for tracking under load by differentiating through predicted object motion and contact. On $18$ InterCap clips, A4R achieves a macro contact F1 of $0.941$ versus $0.690$ for CARI4D-Wild. Across six tasks, $85$ of $125$ videos yielded whole-body references. Tracking succeeded in $76.7\%$ of $10{,}880$ randomized MuJoCo trials without mid-episode object resets. Project updates will be posted at \url{https://swjthedad.github.io/hmh/}.
\end{abstract}

\section{Introduction}
\label{sec:intro}

Monocular third-person videos of human loco-manipulation offer a promising source of large-scale demonstration data for humanoid robots. Such videos capture how humans coordinate locomotion, whole-body posture, and dexterous manipulation while interacting with objects and their surroundings~\cite{grauman2024egoexo4d,allshire2025videomimic}. Their widespread availability and low acquisition cost make them particularly attractive for scaling humanoid data collection beyond the constraints of robot teleoperation~\cite{fu2024humanplus,ze2025twist}. However, converting these visual observations into physically executable humanoid demonstrations remains a fundamental challenge.

Recent work on monocular human--object interaction (HOI) reconstruction has advanced the recovery of human and object motion~\cite{xie2025intertrack,xie2026cari4d}, object geometry~\cite{xue2026rhino}, and hand articulation~\cite{kim2026hari4d}. Yet \textbf{recovering physically consistent interactions from incomplete visual observations} remains challenging. A view wide enough to capture a person's footwork and surroundings may leave only a few pixels for each hand. During mopping, blur and occlusion can obscure whether a hand holds the shaft, slides along it, or lets go. A small depth error can also leave the reconstructed mop head hovering above the floor or penetrating it.

Even with accurate reconstruction, whole-body retargeting remains challenging~\citep{yang2026omniretarget,shin2026hoiretarget,lu2026emr}. Differences in hand geometry and body proportions make it difficult to \textbf{preserve task-relevant contacts and spatial relationships while maintaining balance and avoiding collisions}. For example, during mopping, a humanoid may need to adjust its grip and foot placement to maintain contact between the mop head and the floor. Such adjustments affect whole-body balance and may introduce unintended collisions with nearby walls or furniture.

\begin{figure*}[t]
  \centering
  \includegraphics[width=\textwidth]{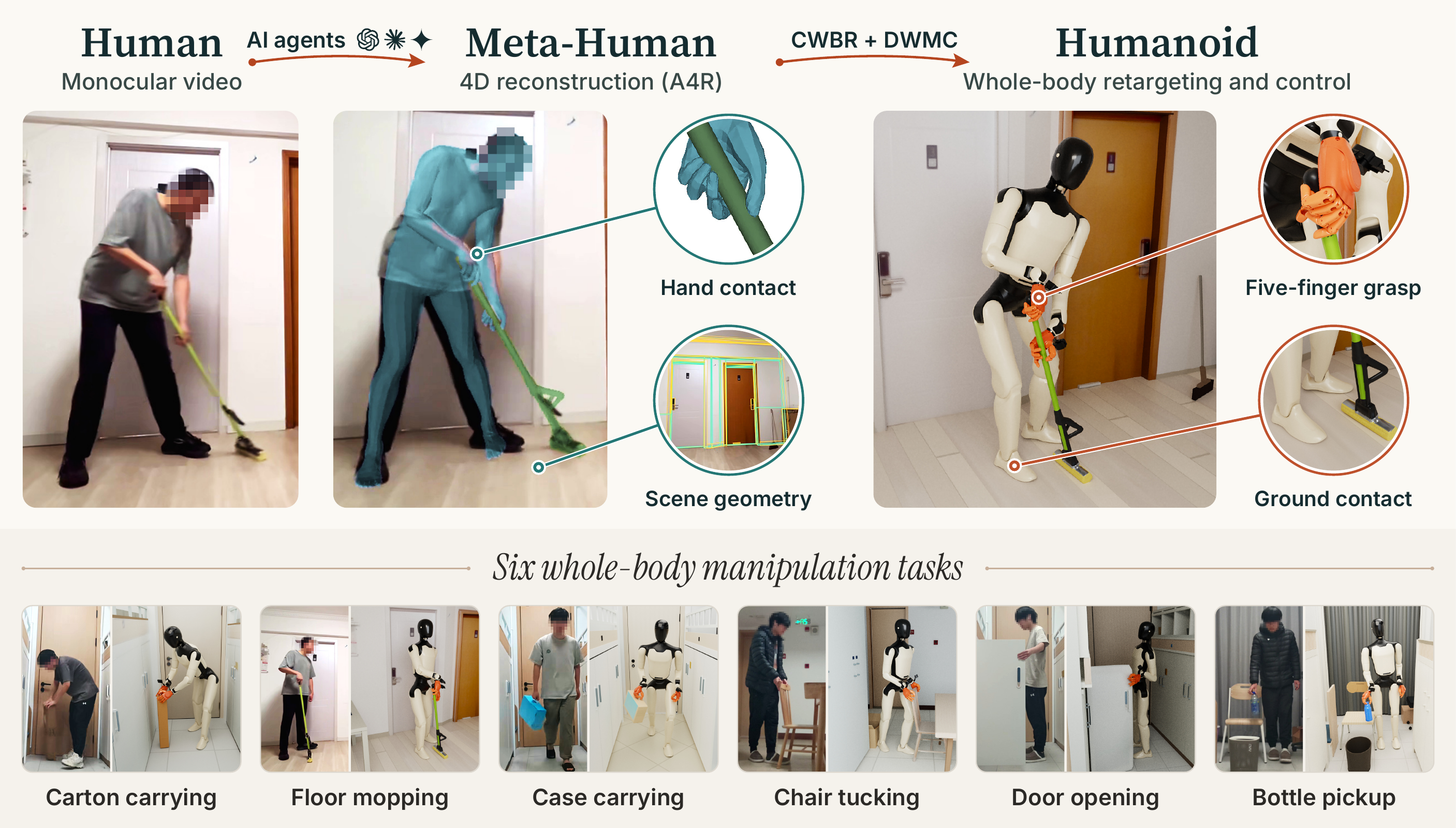}
  \caption{\textbf{Human, Meta-Human, Humanoid.} A4R reconstructs a robot-independent Meta-Human and its surroundings from third-person video. CWBR maps this interaction to a whole-body reference for the AgiBot A3 Ultra. DWMC tracks the reference in MuJoCo by adjusting body and finger commands at $50\,\text{Hz}$.}
  \label{fig:teaser}
\end{figure*}

\textbf{Our key insight is to decouple transferable interaction information from embodiment-specific motion.} Specifically, we preserve object trajectories and task-relevant spatial and contact relationships among the human, objects, and environment, while allowing the humanoid to adapt its grasp, posture, and foot placement to its own physical constraints. In our framework, \textbf{Human, Meta-Human, Humanoid} (Figure~\ref{fig:teaser}), object motion provides evidence about hidden contacts, guides whole-body motion planning, and ultimately becomes a physical outcome that the robot must produce through contact.

\begingroup
\clubpenalty=10000
At the center of this framework is the \emph{Meta-Human}, a robot-independent 4D representation of human motion~\cite{pavlakos2019smplx,romero2017mano}, object trajectories, and contacts in a shared scene. In \emph{Agent-Guided 4D Reconstruction} (\textbf{A4R}), multimodal agents interpret how contacts evolve over time, while the geometry of the object and its surroundings constrains the range of plausible motions. For example, the visible motion of a tool can reveal how an occluded hand moves with it. By distinguishing a sustained hold from a slide or release, A4R can use clear observations elsewhere in the video to constrain hand motion during the hold.\par
\endgroup

Using the recovered contacts as targets, \emph{Contact-Guided Whole-Body Retargeting} (\textbf{CWBR}) adapts the demonstration to the robot's morphology while accounting for balance and the surrounding geometry. Kinematic feasibility alone, however, cannot guarantee that the robot will maintain contact under load. A small change in the object's motion can alter the forces acting on the robot and, in turn, its balance. Our \emph{Differentiable World-Model Control} (\textbf{DWMC}) captures this coupling by jointly modeling robot motion, object motion, and contact. These predictions allow a residual policy~\cite{johannink2019residual} to learn how coordinated adjustments of the fingers and body can maintain contact without compromising balance.

Our contributions are threefold.

\begin{itemize}
    \item \textbf{First}, we resolve contact ambiguities using temporal and geometric cues and decouple interaction constraints from embodiment-specific motion to enable physically feasible whole-body retargeting.

    \item \textbf{Second}, we introduce \textbf{Human, Meta-Human, Humanoid}, a unified pipeline that converts monocular third-person videos into physically executable whole-body humanoid demonstrations in simulation.

    \item \textbf{Third}, our experiments demonstrate the effectiveness of both the individual components and the pipeline as a whole. A4R achieves a macro contact F1 of $0.941$ on InterCap, compared with $0.690$ for CARI4D-Wild. On $52$ real-world clips, CWBR reduces hand--object penetration by over $85\%$ and stance-foot slip by over $97\%$ relative to both HOI-Retarget and EMR. End-to-end evaluation across six tasks in seven rooms yields $85$ whole-body references from $125$ videos, with a tracking completion rate of $76.7\%$ across $10{,}880$ randomized MuJoCo trials.
\end{itemize}
\section{Related Work}
\label{sec:related}

\paragraph{From Human Video to Humanoid Demonstrations.}
Robot datasets often rely on teleoperation~\cite{oneill2024oxe,khazatsky2024droid,bu2025agibotworld}, including whole-body humanoid shadowing~\cite{he2024h2o,he2024omnih2o,fu2024humanplus,ze2025twist}. Egocentric capture brings the camera close to the hands~\cite{grauman2022ego4d,kareer2025egomimic,lepert2025phantom}. A third-person view can also show stance and obstacles~\cite{grauman2024egoexo4d}. VideoMimic~\cite{allshire2025videomimic} learns motion in scene context, and HDMI~\cite{weng2025hdmi} learns to track both humanoid and object states. ReEnact~\cite{chen2026reenact} derives a task specification from video and synthesizes a new execution. We retain the estimated object trajectory and contact timing of each filmed demonstration as tracking targets.

\paragraph{Reconstructing Interactions and Collision Geometry.}
World-frame human motion estimation~\cite{ye2023slahmr,shin2024wham}, hand--object reconstruction~\cite{fan2024hold}, and full-body HOI reconstruction~\cite{huang2022intercap,xie2026cari4d} provide complementary geometric constraints. C2Dex~\cite{ren2026c2dex} aggregates object-side contacts over time for reconstruction and transfer. Agents can also author environments or objectives~\cite{yang2024holodeck,ma2024eureka,wang2024robogen}. Closest to our use of agents, EMBODY~\cite{taouil2026embody} repairs collision geometry using simulated tests on an egocentric demonstration and optimizes hand motion before whole-body refinement. We use multiple third-person recordings to constrain one room model, check wrist clearance and object paths against it, and hold it fixed across the per-clip fits.

\paragraph{Transferring Grasps and Whole-Body Motion.}
Spacetime and interaction constraints~\cite{gleicher1998retargetting,ho2010spatial} inform humanoid motion retargeting~\cite{araujo2025gmr,yang2026omniretarget,lu2026emr,shin2026hoiretarget}. Dexterous retargeting spans hand mapping~\cite{handa2020dexpilot,qin2023anyteleop} and physics-based refinement~\cite{li2025maniptrans,zhao2026dexmachina,pan2025spider}. WholeDex~\cite{tsui2026wholedex} composes motion and grasp priors using robot hand poses to infer object motion. DexWeave~\cite{sun2026dexweave} refines the upper-body interaction chain while preserving lower-body support. We keep the reconstructed object path fixed during retargeting. Contact patches determine wrist and finger targets under joint coupling. Wrist tolerances then constrain the body trajectory over the clip.

\paragraph{Feedback Under Object Dynamics.}
Physics-based imitation~\cite{peng2018deepmimic,peng2021amp,luo2023phc,tessler2024maskedmimic} supports humanoid tracking~\cite{cheng2024exbody,he2025asap,liao2026beyondmimic} and object interaction~\cite{wang2023physhoi,xu2025intermimic}. Differentiable simulation~\cite{xu2022shac} and learned dynamics~\cite{hafner2025dreamerv3,hansen2024tdmpc2,georgiev2025pwm} motivate our use of SuperMimic~\cite{liao2026supermimic}. Dexify~\cite{wang2026dexify} trains hand policies through a geometry-aware model. ContactWM~\cite{yang2026contactwm} represents nearby surface pairs as tokens, and DexIC~\cite{li2026dexic} jointly predicts robot, finger, and object states. Our model predicts contact labels alongside velocity changes. We differentiate through these rollouts with the same stance cost used in MuJoCo and evaluate tracking without mid-episode object resets. Table~\ref{tab:app_related_pos} summarizes selected problem settings.

\section{Method}
\label{sec:method}

\begin{figure*}[t]
  \centering
  \includegraphics[width=\textwidth]{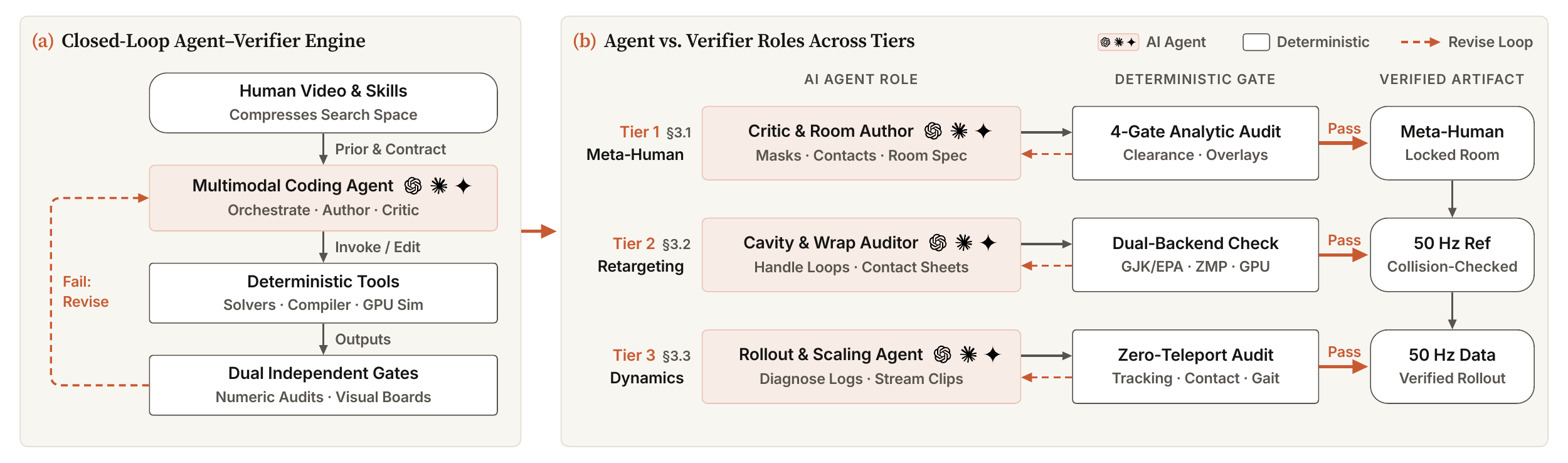}
  \caption{\textbf{Agent and verifier roles across the three stages.} (a) A multimodal agent inspects visual and numerical diagnostics, revises scene specifications, and invokes deterministic tools. (b) In A4R (Tier~1), agents check the reconstructed interaction and room geometry. In CWBR (Tier~2), proximity tests and visual checks identify contact and clearance errors in the $50\,\text{Hz}$ reference. In DWMC (Tier~3), agents inspect failures across simulation seeds and schedule additional training runs. The figure shows the intended checks. Section~\ref{sec:experiments} and Appendix~\ref{app:retarget} report residual errors and exceptions.}
  \label{fig:agent_workflow}
\end{figure*}

Figure~\ref{fig:agent_workflow} shows how the three stages share information and how we check each output. A4R (Section~\ref{sec:metahuman}) reconstructs one shared scene per room and a \emph{Meta-Human} for each clip. CWBR (Section~\ref{sec:retarget}) uses the reconstructed contacts and object trajectory to optimize a whole-body reference for a five-fingered humanoid. DWMC (Section~\ref{sec:dynamics}) trains a feedback controller on the references for each room and evaluates the resulting motion under gravity and contact in MuJoCo. Appendices~\ref{app:related_hw}--\ref{app:dynamics} give the platform specifications, solver settings, and tolerances.

\paragraph{Agent-Orchestrated Closed-Loop Workflow.}
To support reliable end-to-end execution across unconstrained indoor videos, we separate the role of the multimodal coding agent from those of the deterministic solvers and verifiers (Figure~\ref{fig:agent_workflow}). Purely feed-forward pipelines can fail silently under mask leakage, scale drift on thin tools, or depth noise that introduces spurious obstacles along grasp paths. End-to-end language models alone cannot reliably compute millimeter-scale clearances or resolve contact dynamics at $50\,\text{Hz}$. The coding agent neither issues raw motor commands nor bypasses the physics solver. Guided by human video, which constrains the search space, and by explicit skill contracts, the agent orchestrates deterministic perception, optimization, and simulation tools, authors declarative room specifications, visually inspects rendered multi-view contact sheets, and diagnoses failures using structured verification reports. During rollout verification, any mid-episode object-state reset counts as a failure (the ``zero-teleport'' criterion). If an independent numerical or visual check fails, its diagnostics guide the agent's revisions within a bounded loop. We lock the selected representation for downstream use. We test repeatability across two isolated agent sessions on Task~3 (Section~\ref{sec:experiments}).

\subsection{Agent-Guided 4D Reconstruction (A4R)}
\label{sec:metahuman}

\begin{figure*}[t]
  \centering
  \includegraphics[width=\textwidth]{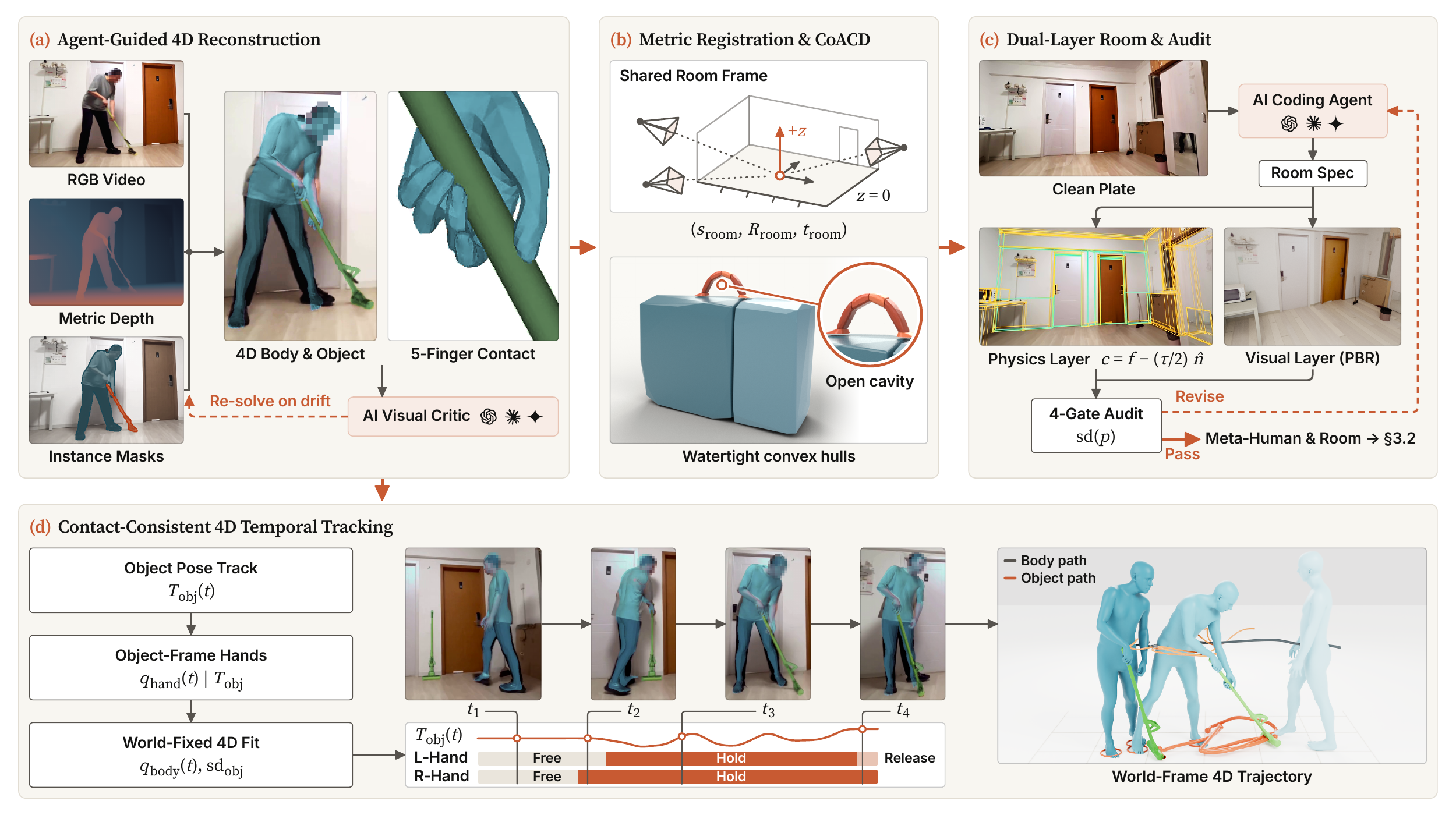}
  \caption{\textbf{A4R reconstructs the Meta-Human and the shared room (Section~\ref{sec:metahuman}).} (a) Monocular depth, masks, and 4D priors refined under AI visual critics. (b) Shared-room metric registration (Equation~\ref{eq:room_reg}) and cavity-preserving convex decomposition keeping closed handles open. (c) Agent-authored dual-layer room decoupling collision boxes from textured visual panels under a four-gate clearance audit. (d) Contact-consistent 4D temporal tracking coupling object pose, object-frame articulated hands, and world-fixed whole-body fitting.}
  \label{fig:metahuman}
\end{figure*}

\paragraph{Two-Phase Reconstruction.}
A4R shares geometry across clips and fits motion separately for each demonstration (Figure~\ref{fig:metahuman}).

\begin{itemize}
  \item \textbf{Phase~I (Shared Scene Geometry).} We estimate body geometry, masks, and metric depth, verify the masks, and register clips from the same room in a common frame. Multi-view synthesis produces one template-free mesh per object, with scale calibrated across clips.
  \item \textbf{Phase~II (Per-Video Motion and Contact).} An agent-supervised solver fits the object's 6-DoF trajectory to silhouettes and depth with temporal smoothing. The moving object provides a local frame for hand tracking.
\end{itemize}

\paragraph{Hand Pose under Blur and Occlusion.}
A multimodal agent reviews time-ordered hand crops and full frames before and after each apparent contact change. For each hand it specifies a time interval, the hand patches and object regions in contact, and their relative motion. For example, a palm and opposing fingers may touch opposite sides of the same band along a mop shaft. If neighboring frames leave a transition ambiguous, the agent records a time interval.

The solver fits the hand over the clip. Let $T_o(t)$ and $T_h(t)$ map the object and wrist frames into the room. For each stable hold $I$, we fit a single object-relative wrist pose $G_I$ with small, smooth deviations, so $T_o(t)^{-1}T_h(t)\approx G_I$ for $t\in I$. A clear view on either side of an occlusion thus constrains the wrist throughout the hold while the fingers can adjust. For a slide, contact points may move along the surface. Release ends the constraint. A new grasp starts a separate interval.

We then jointly fit the SMPL-X body and MANO hands in the room frame. The object's signed-distance field penalizes contact gaps and penetration, and floor anchors constrain the stance feet. Agents inspect rendered views and hand crops to trigger local refitting (Figure~\ref{fig:app_metahuman_flow}). Multiple finger configurations can still explain a fully hidden grasp.

\paragraph{Shared-Room Metric Registration and Cavity-Preserving Convex Decomposition.}
For episode $e$, the similarity transform $(s_{\text{reg},e}, R_{\text{reg},e}, t_{\text{reg},e})$ maps points from the clip's local reconstruction frame to the shared coarse room frame. The human-height prior gives $g_e$ in local reconstruction units per meter, so $g_e s_{\text{reg},e}$ is measured in coarse room units per meter. We take the reciprocal of the median across episodes to obtain the shared metric scale $s_{\text{room}}$. The room rotation $R_{\text{room}}$ aligns the floor normal with $+z$, and the translation $t_{\text{room}}$ places the floor surface at $z=0$. The resulting scale $s_e$, rotation $R_e$, and translation $t_e$ map the clip into the metric room frame and are given by
\begin{equation}
\begin{aligned}
  s_{\text{room}} &= \big(\operatorname{median}_{e}\; g_e\, s_{\text{reg},e}\big)^{-1}, \\
  s_e &= s_{\text{room}} s_{\text{reg},e}, \quad R_e = R_{\text{room}} R_{\text{reg},e}, \\
  t_e &= s_{\text{room}} R_{\text{room}} t_{\text{reg},e} + t_{\text{room}}.
\end{aligned}
\label{eq:room_reg}
\end{equation}
We enforce cross-clip object-scale consistency by using a single shared metric object mesh for each rigid object. We decompose the mesh into watertight convex hulls using CoACD~\citep{wei2022coacd}. For objects with hollow handles, such as carried cases, an automated cavity check triggers local refinement whenever a coarse hull bridges the handle opening, preserving space for finger insertion (Figure~\ref{fig:metahuman}b).

\paragraph{Agent-Authored Dual-Layer Room Twin and Clearance Audit.}
Surface noise in raw depth scans can introduce millimeter-scale protrusions that induce spurious collisions. A coding agent iteratively authors a declarative room specification from calibrated cameras, person-free temporal-median clean plates, 2D occupancy maps, and observed human--scene contact constraints (Figure~\ref{fig:metahuman}c). A deterministic compiler constructs two MuJoCo layers. The \textbf{collision layer} consists of watertight oriented boxes extruded strictly outward from the inward-facing room surfaces. The non-colliding \textbf{visual layer} uses textures from clean plates and object texture atlases projected from the input videos. The room audit combines two signed-distance checks for the person and moving object, a GPU simulation preflight, and visual inspection of overlays (Appendix~\ref{app:metahuman}). The agent receives diagnostics for each violation. Once all gates pass, the room twin is locked and reused for newly filmed clips.

\subsection{Contact-Guided Whole-Body Retargeting (CWBR)}
\label{sec:retarget}

\begin{figure}[t]
  \centering
  \includegraphics[width=\columnwidth]{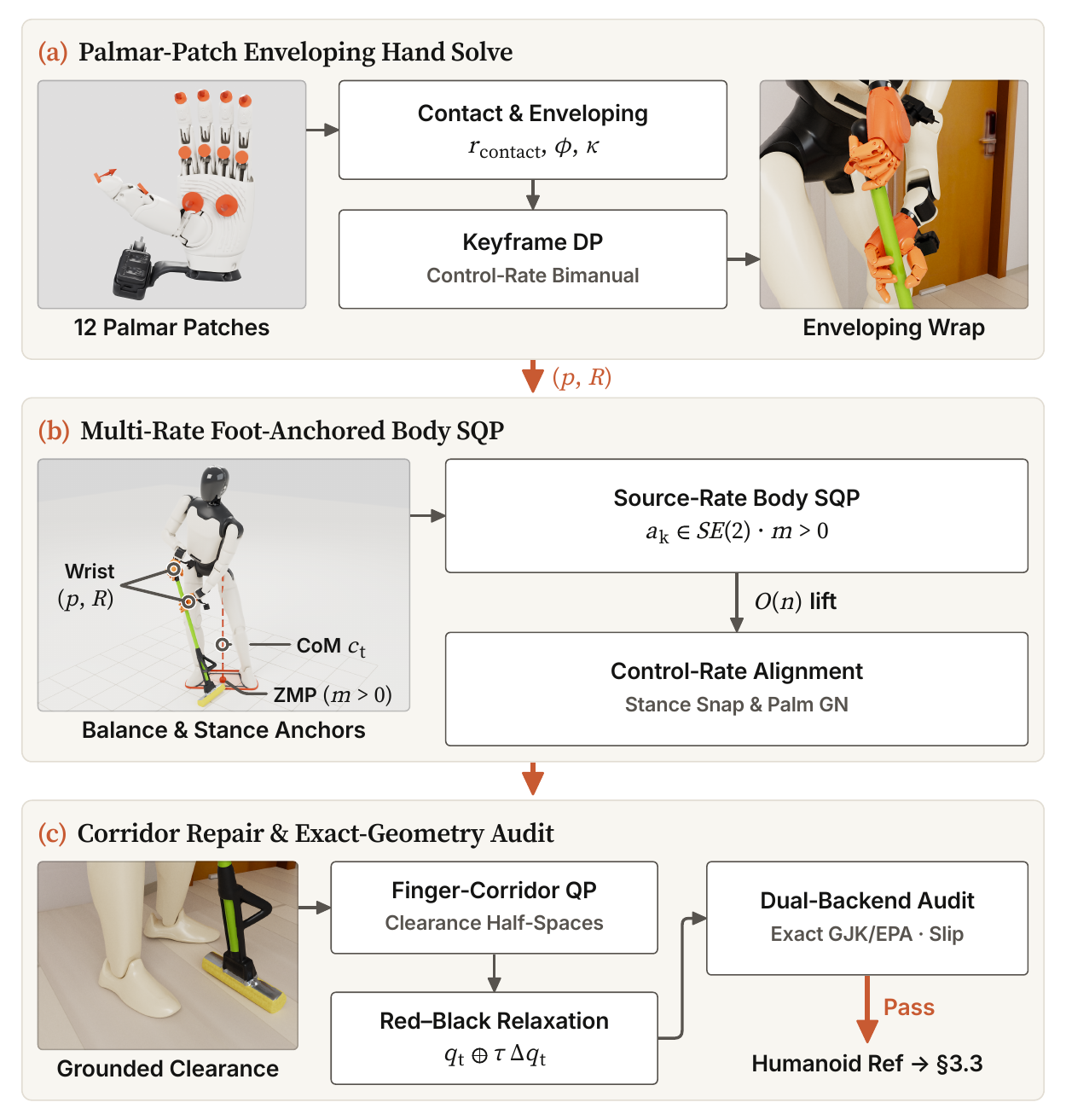}
  \caption{\textbf{CWBR transfers hand contacts and plans whole-body motion at multiple rates (Section~\ref{sec:retarget}).} (a) Twelve-patch palmar contact transfer and task-agnostic enveloping-grasp optimization in the object frame (Equation~\ref{eq:hand_opt}). (b) Whole-clip body SQP enforces variable-height ZMP balance at the video frame rate (Equation~\ref{eq:zmp}). We then upsample the body trajectory to $50\,\text{Hz}$ and align it to the palm anchors. (c) Finger-corridor repair, manifold smoothing, and dual-backend exact-geometry auditing.}
  \label{fig:retarget}
\end{figure}

Standard keypoint retargeters can fail in cluttered indoor scenes because human and robot hands differ in proportions and joint coupling. Solving for the body first can disrupt grasp contact, while unconstrained tracking permits foot slip and collisions with the room. CWBR first solves for the hands in the object frame provided by A4R, then uses the resulting wrist targets for whole-body optimization (Figure~\ref{fig:retarget}). Appendix~\ref{app:retarget} gives the solver schedules and smoothing procedures.

\paragraph{Palmar-Patch Contact Transfer and Enveloping Hand Retargeting.}
We partition each hand's inner surface into twelve anatomical contact patches (radial/ulnar palm plus proximal and distal phalanges of all five digits). Per frame, human-to-object signed distances $d_i$, witness points $t_i$ (scaled by the robot-to-human hand ratio and re-projected onto the object), outward normals $n_i$, and upstream contact confidences define temporally smoothed patch weights $w_i \in [0, 1]$. For each hand $h$, we optimize its wrist pose $(p,R)$ in the object frame and its active finger coordinates $u_h$, the corresponding block of the bilateral actuator vector $u\in\mathbb{R}^{20}$ in Appendix~\ref{app:related_hw}. We recover the passive joint angles analytically from the linkage map and solve
\begin{equation}
\begin{aligned}
  \min_{x = (p,\, R,\, u_h)}\; \frac{1}{2}\Bigg(&\sum_{i} w_i \big\lVert r_i^{\text{contact}}(x) \big\rVert^2 \\
  &+ \big\lVert r_{\text{posture}}(x) \big\rVert^2 + \kappa^2 \big\lVert r_{\text{coll}}(x) \big\rVert^2\Bigg),
\end{aligned}
\label{eq:hand_opt}
\end{equation}
where $r_i^{\text{contact}}$ aligns the hand patch with the object surface, anchors it to its regional witness point, and favors anti-aligned hand and object surface normals. The posture residual $r_{\text{posture}}$ regularizes free digits, and $r_{\text{coll}}$ penalizes hand--object and self-collision under a continuation schedule on $\kappa$. Let $\mathcal{A}$ index the active distal phalangeal patches and let $\hat{n}_{\text{palm}}$ be the unit palm normal in the object frame. With the palm in contact and $\mathcal{A}\ne\varnothing$, the condition $-\min_{i\in\mathcal{A}} n_i^\top\hat{n}_{\text{palm}}>0$ detects opposition across the object. The continuous enveloping indicator $\phi\in[0,1]$ then modulates the weights of palm contact, finger curl, and thumb opposition in Equation~\ref{eq:hand_opt}, using the local handle axis estimated from the weighted contact normals. Dynamic programming links multi-seed keyframe solutions and accounts for bimanual clearance when the hands approach. The resulting sequence warm-starts dense control-rate hand optimization.

\paragraph{Multi-Rate Foot-Anchored Body SQP and Exact-Geometry Auditing.}
We downsample the object-anchored wrist targets to the video frame rate and segment foot stance intervals. An elastic conic SQP solver (Clarabel) jointly optimizes the whole-clip body motion, planar stance-foot anchors $a_k\in SE(2)$, and an explicit center-of-mass (CoM) trajectory $c_t$. The solver tracks posture subject to bounded wrist-pose tolerances, flat-foot stance constraints, swing-foot clearance, and linearized constraints on room and self-collisions. For a level support plane at $z=0$, we omit external manipulation wrenches from this kinematic criterion, neglect the rate of change of angular momentum about the CoM and assume positive normal support force ($g+\ddot c_z>0$), where $g$ is the magnitude of gravitational acceleration. At frame $t$, the \textbf{variable-height zero-moment-point (ZMP) constraint} uses a point $v_j$ and inward unit normal $n_j$ for each support-polygon edge $j\in\mathcal{E}_{\text{sup}}(t)$. Suppressing the time index on $c_t$ and its derivatives gives
\begin{equation}
\begin{aligned}
  (g + \ddot{c}_z)\big(n_j^\top (c_{xy} - v_j) - m\big) &- c_z\, n_j^\top \ddot{c}_{xy} \ge 0, \\
  &\forall\, j \in \mathcal{E}_{\text{sup}}(t),
\end{aligned}
\label{eq:zmp}
\end{equation}
where $m>0$ is the minimum inward distance from the ZMP to each support edge. We upsample the body trajectory to $50\,\text{Hz}$ using spline interpolation, followed by linear-time acceleration smoothing, stance-foot contact projection, and palm-anchored Gauss--Newton alignment. This avoids a second SQP solve at the control rate. A temporal finger-corridor QP repairs residual finger--scene and inter-hand intrusions, followed by guarded manifold relaxation. Before export to dynamics learning, a \textbf{dual-backend exact-geometry audit} checks clearances with exact convex GJK/EPA and the simulator's narrow-phase collision checker. We also verify the ZMP margin, stance-foot slip, and passive-linkage consistency, and run a two-step GPU forward-simulation check (Appendix~\ref{app:retarget}).

\subsection{Differentiable World-Model Control (DWMC)}
\label{sec:dynamics}

\begin{figure}[t]
  \centering
  \includegraphics[width=\columnwidth]{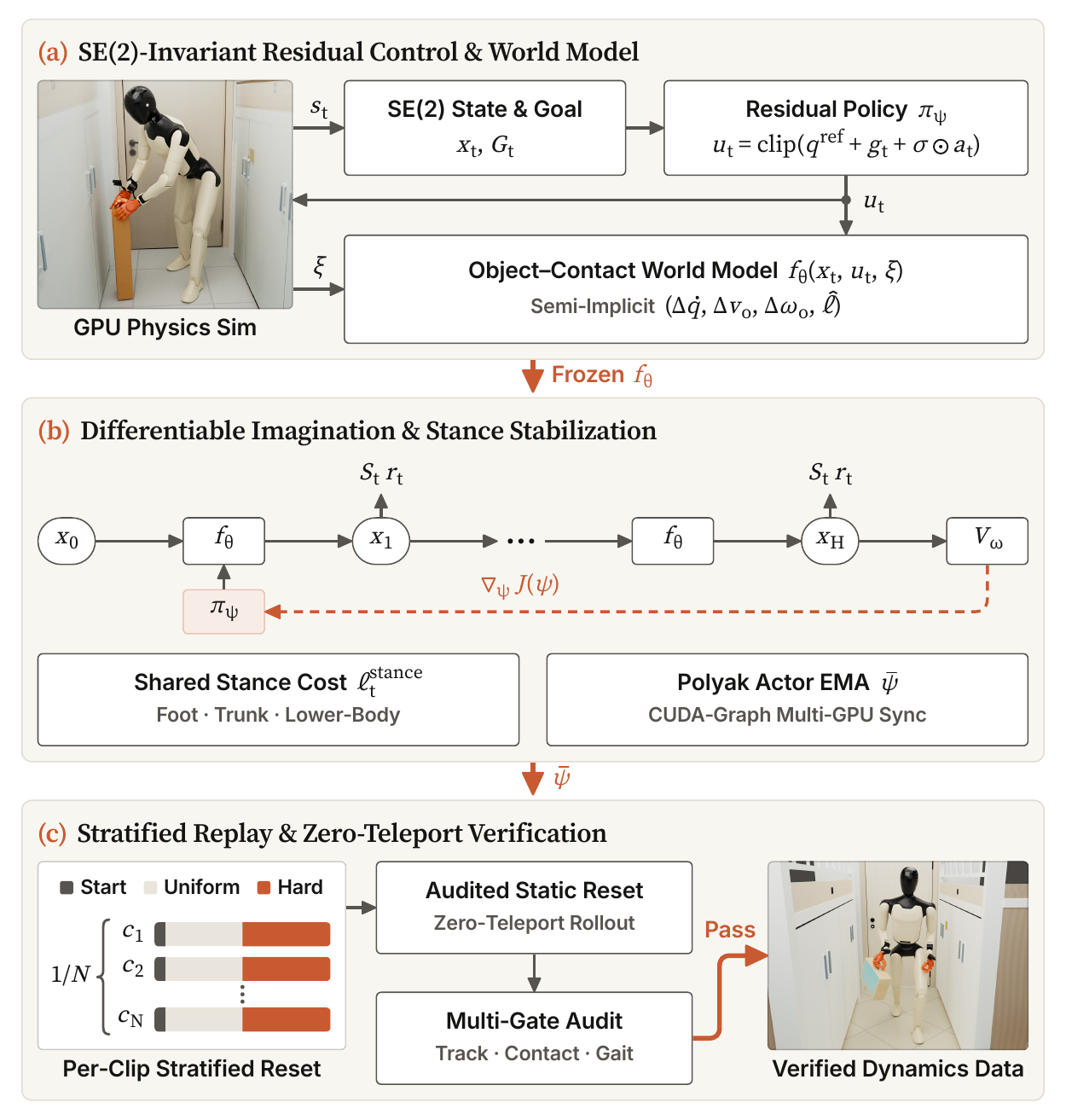}
  \caption{\textbf{DWMC trains and evaluates residual policies for reference tracking (Section~\ref{sec:dynamics}).} (a) $SE(2)$-invariant residual policy (Equation~\ref{eq:res_action}) and semi-implicit object--contact world model (Equation~\ref{eq:semi_implicit}). (b) Differentiable soft-survival imagination rollouts (Equation~\ref{eq:imag_obj}) with shared stance-phase stabilization and Polyak actor EMA. (c) Per-clip stratified reset sampling (Equation~\ref{eq:strat_reset}), rollouts with zero mid-episode object-state overrides, and multi-gate verification.}
  \label{fig:dynamics}
\end{figure}

Open-loop PD replay can fail even when the CWBR reference clears the room geometry. Building on SuperMimic~\cite{liao2026supermimic}, we train residual policies for object interaction in GPU-parallel rigid-body simulation (Figure~\ref{fig:dynamics}). We train the controllers separately for each reconstructed room. Appendix~\ref{app:dynamics} describes the world model, randomization ranges, and training settings.

\paragraph{\texorpdfstring{$SE(2)$}{SE(2)}-Invariant Residual Control and Object--Contact World Model.}
Each training world samples a privileged dynamics context $\xi$ (torso CoM offset, encoder bias, and object mass/inertia scale) for the world model and critic. The simulated actor observes the \textbf{translation- and yaw-invariant ($SE(2)$-invariant) state} $x_t$ derived from simulator state $s_t$. It contains base height, local gravity, base twist, joint positions and velocities, base-frame object pose and twist, and contact signals for both hand--object pairs and the prohibited lower-body--object contact channel. Given $x_t$ and the lookahead reference goal $\mathcal{G}_t$, policy $\pi_\psi$ produces a normalized residual action $a_t$. Per-joint scales $\sigma$ convert it to an offset from the kinematic reference $q_t^{\text{ref}}$. With an optional validation-gated grip offset $g_t$, the joint target is
\begin{equation}
  u_t = \operatorname{clip}\!\big(q_t^{\text{ref}} + g_t + \sigma \odot a_t,\; q^{\text{lo}},\, q^{\text{hi}}\big),
  \label{eq:res_action}
\end{equation}
where targets and limits refer to the $51$ actuated coordinates. The full configuration also includes the floating base and passive joints. A softplus-smoothed clamp provides gradients near the limits during model-based training. The world model $f_\theta(x_t,u_t,\xi)$ predicts velocity increments $(\Delta\dot q,\Delta v_o,\Delta\omega_o)$ and next-step contact logits $\hat\ell$. The object velocities $v_o^b,\omega_o^b$ and their increments are expressed in the robot base frame. The base-to-world rotation $R$ maps them into the world frame used for object position $p_o$ and orientation quaternion $\mathbf q_o$. For a free rigid object, with control step $h$ and integration weighting factor $\nu\in[0,1]$, semi-implicit integration gives
\begin{equation}
\begin{aligned}
  \dot q' &= \dot q + \Delta\dot q, \qquad q' = q \oplus \big[h(\dot q+\nu\,\Delta\dot q)\big], \\
  p_o' &= p_o + hR\,(v_o^b+\nu\,\Delta v_o), \\
  \delta\varphi_o &= hR\,(\omega_o^b+\nu\,\Delta\omega_o), \\
  \mathbf q_o' &= \operatorname{norm}\!\big(\operatorname{Exp}_q(\delta\varphi_o)\otimes\mathbf q_o\big).
\end{aligned}
\label{eq:semi_implicit}
\end{equation}
Here $\dot q$ denotes generalized velocity. The configuration update $\oplus$ uses Euclidean addition for joint angles and base translation and integrates floating-base orientation on $SO(3)$. The quaternion exponential map $\operatorname{Exp}_q$ converts the world-frame rotation vector $\delta\varphi_o$ to a unit quaternion. We train $f_\theta$ via multi-step BPTT using scale-normalized state MSE and binary cross-entropy between predicted contact logits and simulator contact labels (Appendix~\ref{app:dynamics}).

\paragraph{Differentiable Imagination, Stance Stabilization, and Polyak EMA.}
From each replayed state, $\pi_\psi$ generates an $H$-step imagined rollout through frozen $f_\theta$. We use direct first-order backpropagation to maximize the mean of the following per-rollout soft-survival return,
\begin{equation}
\begin{aligned}
  J_{\mathrm{roll}}(\psi) &= \sum_{t=0}^{H-1} \gamma^t S_t\, r_t + \gamma^H S_H \min\!\big(V_\omega(x_H),\, V_{\max}\big), \\
  S_t &= \prod_{k < t}(1 - p_k),
\end{aligned}
\label{eq:imag_obj}
\end{equation}
where $\gamma$ is the discount factor, $S_t$ is the survival weight ($S_0=1$), and the terminal value predicted by the critic $V_\omega$ is capped at $V_{\max}$. The notation suppresses the privileged context $\xi$ supplied to the critic. The normalized anchor/object excursion error $\epsilon_t$ determines the soft termination probability $p_t=\operatorname{sigmoid}((\epsilon_t-1)/\tau)$. It exceeds $1/2$ when $\epsilon_t>1$, and the temperature $\tau>0$ controls the sharpness of the transition. The reward $r_t$ combines posture, world-frame and base-frame object tracking, hand-contact phase agreement, action-rate smoothness, and a \textbf{shared differentiable stance-phase cost $\ell_t^{\text{stance}}$}. In both MuJoCo and imagined rollouts, this cost uses reference stance masks to penalize stance-foot slip, sole tilt, and trunk lean. The lower-body--object termination signal is intended to discourage knee or shin bracing. We report contact-free tracking separately in the evaluation (Section~\ref{sec:exp_setup}). To reduce policy oscillation across training iterations, we maintain a Polyak actor EMA $\bar\psi\leftarrow\beta\bar\psi+(1-\beta)\psi$ and periodically average parameters across GPUs (Appendix~\ref{app:dynamics}).

\paragraph{Audited Resets, Stratified Multi-Clip Sampling, and Rollout Verification.}
A chronological scan finds the earliest statically admissible reset frame in each clip. The object must be supported by a surface or a closed grasp, including during standing-start ($t=0$) approach phases. Evaluation rollouts reset once at initialization and use zero mid-episode object-state overrides. To preserve replay coverage for solved clips, we sample each of the $N$ room clips with probability $1/N$. For clip $c$, let $\mathcal B_c$ contain its $n_c$ reset bins, with start bin $b_c^{\text{start}}$. Equation~\ref{eq:strat_reset} gives the joint probability of clip $c$ and bin $b\in\mathcal B_c$.
\begin{equation}
\begin{aligned}
  p_{c,b} = \frac{1}{N}\Bigg[\, &\alpha_{\text{start}}\,\mathbf{1}\!\big[b = b_c^{\text{start}}\big] + \frac{\alpha_{\text{unif}}}{n_c} \\
  &+ \alpha_{\text{hard}}\,\operatorname{softmax}_{b' \in \mathcal B_c}\!\left(-\eta\,\frac{V_{b'}}{V_{\max}}\right)_b \,\Bigg],
\end{aligned}
\label{eq:strat_reset}
\end{equation}
where $V_{b'}$ is the value estimate for bin $b'$ and $\eta$ is the inverse temperature controlling the preference for low-value bins. The nonnegative mixture weights satisfy $\alpha_{\text{start}}+\alpha_{\text{unif}}+\alpha_{\text{hard}}=1$. We report tracking, contact safety, and gait stability separately for the selected episodes (Table~\ref{tab:master_dynamics}). Newly filmed clips from the same space can be processed directly through Sections~\ref{sec:metahuman}--\ref{sec:dynamics} using the locked room twin.

\section{Experiments}
\label{sec:experiments}

We evaluate reconstruction on $18$ InterCap clips, retargeting on $52$ clips, and closed-loop tracking on $85$ references. All humanoid results are from simulation.

\subsection{Experimental Setup and Metrics}
\label{sec:exp_setup}

We simulate the $60\,\text{kg}$ AgiBot A3 Ultra ($51$ actuated and $12$ passive joints) in MuJoCo-Warp~\cite{todorov2012mujoco} at $50\,\text{Hz}$ with $5\,\text{ms}$ substeps. We randomize dynamics across $4{,}096$ parallel worlds on four RTX~4090 GPUs per room (Appendices~\ref{app:related_hw} and~\ref{app:dynamics}).

We recorded $125$ monocular videos in seven rooms. Each task has $20$ recordings except floor mopping, which has $25$. The tasks are carton carrying in a corridor, floor mopping, carrying a case with a hollow handle in two separate rooms, bimanual chair tucking, opening a hinged closet door, and picking up a bottle from a chair (Tasks~1--6 in Table~\ref{tab:master_dynamics}).

\begin{table}[!b]
  \caption{\textbf{Monocular reconstruction on 18 InterCap clips.}}
  \label{tab:intercap}
  \centering
  \small
  \setlength{\tabcolsep}{2.5pt}
  \renewcommand{\arraystretch}{1.18}
  \begin{tabular*}{\columnwidth}{@{\extracolsep{\fill}}lrr@{}}
    \toprule
    \textbf{Metric} & \textbf{CARI4D-Wild} & \textbf{Ours} \\
    \midrule
    Object Chamfer PA (cm) $\downarrow$ & 73.82 & \textbf{5.90} \\
    Object scale error (\%) $\downarrow$ & 22.5 & \textbf{7.9} \\
    Macro contact F1 $\uparrow$ & 0.690 & \textbf{0.941} \\
    Hold contact gap (mm) $\downarrow$ & 570.0 & \textbf{5.6} \\
    Hand PA-MPJPE (mm) $\downarrow$ & 12.5 & \textbf{10.9} \\
    Body PA-MPJPE (mm) $\downarrow$ & \textbf{30.6} & 40.3 \\
    \bottomrule
  \end{tabular*}
\end{table}

\emph{Yield} is the fraction of videos that produced a reference for dynamics evaluation. For bottle pickup, $17$ videos passed screening and $15$ entered evaluation. We train room-specific policies with seed~$0$ and select checkpoints on \texttt{S1}. We run $128$ trials per reference ($64$ each on \texttt{S2} and \texttt{S3}) and pool trials across rooms. No trial includes a mid-episode object-state write.

The three rates share a denominator. \textbf{SR} is the fraction of trials that track the anchor and object from the admissible reset frame to the end of the reference. \textbf{Safe SR} additionally requires no lower-body contact with the object. \textbf{Stable SR} also requires acceptable pelvis posture, stance tilt $\leq 8^\circ$, and mean slip $\leq 12\,\text{cm/s}$.

\subsection{Human to Meta-Human: InterCap 4D Benchmark and Room Audits}
\label{sec:exp_metahuman}

We evaluate both A4R and CARI4D-Wild~\cite{xie2026cari4d} on monocular RGB video from InterCap~\cite{huang2022intercap}. The $18$ clips span $4{,}779$ frames, with three clips each for chair, skateboard, stool, suitcase, toolbox, and umbrella. As a check, the evaluator returns zero error and an F1 score of one when comparing the ground truth with itself.

\paragraph{Contact and pose accuracy.}
A4R achieves higher macro contact F1 ($0.941$ vs.\ $0.690$) and a smaller gap during holds (Table~\ref{tab:intercap}). These gains coexist with higher body pose error and higher unaligned hand error ($40.4$ vs.\ $37.5\,\text{mm}$). Mean penetration volume is also higher ($24.78$ vs.\ $3.21\,\text{cm}^3$), driven in part by two chair clips. Table~\ref{tab:app_intercap_full} reports the full comparison, including the privileged-input ProtoA baseline.

The $92.0\%$ reduction in aligned object Chamfer error is sensitive to two categories. Wild reaches $163.02\,\text{cm}$ on the stool and $242.12\,\text{cm}$ on the toolbox. Averaging the other four categories gives $5.38\,\text{cm}$ for A4R and $9.45\,\text{cm}$ for Wild (Table~\ref{tab:app_intercap_cat}).

\begin{table}[!b]
  \caption{\textbf{Whole-body retargeting on 52 clips.} Values are clip means. We evaluate EMR hand contacts on the fixed object path.}
  \label{tab:retarget}
  \centering
  \small
  \setlength{\tabcolsep}{1.7pt}
  \renewcommand{\arraystretch}{1.18}
  \begin{tabular*}{\columnwidth}{@{\extracolsep{\fill}}lrrr@{}}
    \toprule
    \textbf{Metric} & \textbf{HOI-Retarget} & \textbf{EMR} & \textbf{Ours} \\
    \midrule
    Room penetration (mm) $\downarrow$ & 122.73 & 60.49 & \textbf{0.00} \\
    Hand penetration (mm) $\downarrow$ & 63.67 & 87.07 & \textbf{9.06} \\
    Hand gap (mm) $\downarrow$ & 6.16 & 12.10 & \textbf{0.00} \\
    ZMP violations (\%) $\downarrow$ & 74.7 & 62.1 & \textbf{0.15} \\
    Stance slip (cm/s) $\downarrow$ & 9.23 & 9.31 & \textbf{0.24} \\
    \bottomrule
  \end{tabular*}
\end{table}

\begin{table*}[t]
  \caption{\textbf{Trajectory yield and closed-loop tracking across six manipulation tasks in MuJoCo.}}
  \label{tab:master_dynamics}
  \centering
  \small
  \renewcommand{\arraystretch}{1.25}
  \setlength{\tabcolsep}{4pt}
  \begin{tabular*}{\textwidth}{@{\extracolsep{\fill}}lrrrrrr@{}}
    \toprule
    \textbf{Task} & \textbf{Videos} & \textbf{Trajectories} & \textbf{Yield (\%)} & \textbf{SR (\%)} & \textbf{Safe SR (\%)} & \textbf{Stable SR (\%)} \\
    \midrule
    Carton carrying & 20 & 17 & 85.0 & 75.0 & 72.2 & 32.3 \\
    Floor mopping & 25 & 16 & 64.0 & 89.6 & 88.3 & 44.4 \\
    Case carrying & 20 & 20 & 100.0 & 72.3 & 71.6 & 47.3 \\
    Chair tucking & 20 & 10 & 50.0 & 99.5 & 98.9 & 83.8 \\
    Door opening & 20 & 7 & 35.0 & 42.0 & 33.4 & 11.6 \\
    Bottle pickup & 20 & 15 & 75.0 & 71.8 & 64.3 & 54.2 \\
    \midrule
    \textbf{Overall} & \textbf{125} & \textbf{85} & \textbf{68.0} & \textbf{76.7} & \textbf{73.6} & \textbf{46.3} \\
    \bottomrule
  \end{tabular*}
\end{table*}

\paragraph{Room geometry and repeatability.}
For Tasks~1--5 the room audit reports $0.00\,\text{mm}$ human and moving-object penetration and $93.5$--$191.3\,\text{mm}$ wrist clearance (Table~\ref{tab:app_rooms}). For Task~6, the retargeted robot has $0.00\,\text{mm}$ scene penetration in a room with solid chair and bin geometry. On Task~3, two isolated sessions using disjoint four-clip subsets recovered case sizes of $293.5\times126.8\times364.9$ and $294.0\times123.0\times356.0\,\text{mm}$. The absolute differences of $0.5$, $3.8$, and $8.9\,\text{mm}$ measure repeatability across sessions. CoACD preserved the handle opening with $8$--$11$ hulls.

\subsection{Meta-Human to Humanoid: Six-Task Retargeting Benchmark}
\label{sec:exp_retarget}

We evaluate CWBR, HOI-Retarget~\cite{shin2026hoiretarget}, and EMR~\cite{lu2026emr} on the same $52$ clips. Table~\ref{tab:retarget} uses \texttt{libccd} for hand--object penetration throughout. For EMR, we evaluate hand contact against the same fixed object trajectory used by CWBR. Using EMR's own path instead reduces its mean hand gap from $12.10$ to $1.43\,\text{mm}$ and penetration from $87.07$ to $74.73\,\text{mm}$ (Table~\ref{tab:app_hand_contacts}).

\paragraph{Contact and balance.}
A small penetration depth can also indicate a missed contact. For the bottle, HOI-Retarget has zero reported hand penetration but a $21.34\,\text{mm}$ gap. For the hinged door, the two baselines penetrate the object by $191.3$ and $214.9\,\text{mm}$, respectively. Across all clips, CWBR reduces both the gap and penetration. The choice of collision checker matters, particularly for thin mop shafts. Our mean hand penetration is $9.06\,\text{mm}$ with \texttt{libccd} and $2.69\,\text{mm}$ with GJK/EPA.

CWBR also reduces stance slip and the ZMP violation rate, at the cost of higher leg jerk than either baseline. The mean of the clip-level median ZMP margins is $+46.2\,\text{mm}$. For mopping, several aggregate metrics exceed the nominal audit thresholds (Appendix~\ref{app:retarget}). On $12$ clips, removing the second control-rate SQP reduces wall time from $5{,}855$ to $424\,\text{s}$ ($13.8\times$) and lowers P95 hand and body accelerations by $56.4\%$ and $26.9\%$, respectively.

\subsection{Closed-Loop Dynamics and Scaling Across Six Tasks}
\label{sec:exp_dynamics}

Of the $125$ videos, $85$ yielded references for dynamics evaluation ($68.0\%$). Table~\ref{tab:master_dynamics} separates this yield from the fraction of trials tracking a retained reference to completion. Chair tucking illustrates the distinction. Only $10$ of $20$ videos yielded references, yet the controllers completed $1{,}273$ of $1{,}280$ trials on those ten references.

\paragraph{Tracking under load.}
With residuals bounded at $\pm 0.25\,\text{rad}$ for the body and $\pm 0.15\,\text{rad}$ for the fingers, the controllers completed $8{,}345$ of $10{,}880$ trials (\textbf{76.7\%}). The mean completion fraction was $90.8\%$, and $73$ of $85$ references reached an SR of at least $50\%$ (Table~\ref{tab:app_trial_counts}). Appendix~\ref{app:room_benchmark} reports the separate $20$-clip benchmark.

Adding the lower-body contact check reduced the pooled rate to $73.6\%$. Requiring stable gait as well reduced it to $46.3\%$. For mopping, the controllers tracked the reference to completion in $89.6\%$ of trials, yet only $44.4\%$ also met the contact and gait criteria. Door opening was the hardest task ($42.0\%$ SR, $11.6\%$ Stable SR). Lateral pulls coincided with large stance tilt ($13.4^\circ$), although the best door reference reached $96.1\%$ SR. Appendix~\ref{app:trajectories} shows example rollouts.

\paragraph{Reference Versions and Training Set Size.}
\label{sec:scaling}
Swapping regenerated references under fixed policies reduces the number of clips meeting the strict criterion from $14/15$ to $0/15$ (median start shift $9.45\,\text{cm}$ and $10.66^\circ$). Under a fixed single-GPU budget, expanding the training set from $21$ to $62$ clips raises the strict count from $15$ to $20$ but reduces the fraction from $71.4\%$ to $32.3\%$. The force-verified count changes from $12/21$ to $15/62$. Successful trials on the original clips decline from $722$ to $502$.

\subsection{Ablations, World-Model Accuracy, and Failures}
\label{sec:ablations}

\paragraph{Controller comparison on fixed references.}
We evaluated each controller on the same six carton and six mop references, with $64$ trials per reference on \texttt{S2} (Table~\ref{tab:controller_comparison}). Joint PD replay completed no trials and reached a mean completion fraction of $16.1\%$. After Phase~II, the baseline world-model (WM) controller completed $340$ of $768$ trials and the stabilized controller completed $506$. The $21.6$ percentage point gain compares full configurations trained with $750.7$ and $682.7$ million transitions, respectively. It cannot be attributed to Polyak averaging alone (Table~\ref{tab:app_stab}).

\begin{table}[H]
  \caption{\textbf{Controller comparison on 12 fixed references.} We report SR and mean completion fraction (CF) in percent on \texttt{S2}. I and II denote training phases.}
  \label{tab:controller_comparison}
  \centering
  \small
  \setlength{\tabcolsep}{1.8pt}
  \renewcommand{\arraystretch}{1.18}
  \begin{tabular*}{\columnwidth}{@{\extracolsep{\fill}}lrrrr@{}}
    \toprule
    \textbf{Controller} & \makecell[r]{\textbf{Carton}\\\textbf{SR}} & \makecell[r]{\textbf{Mop}\\\textbf{SR}} & \makecell[r]{\textbf{Overall}\\\textbf{SR}} & \makecell[r]{\textbf{Mean}\\\textbf{CF}} \\
    \midrule
    PD replay & 0.0 & 0.0 & 0.0 & 16.1 \\
    Baseline WM (I) & 13.8 & 65.6 & 39.7 & 61.9 \\
    Baseline WM (II) & 34.9 & 53.6 & 44.3 & 63.2 \\
    Stabilized WM (I) & 46.1 & 78.4 & 62.2 & 75.4 \\
    \textbf{Stabilized WM (II)} & \textbf{51.0} & \textbf{80.7} & \textbf{65.9} & \textbf{76.9} \\
    \bottomrule
  \end{tabular*}
\end{table}

\paragraph{Stability and tracking accuracy.}
In a separate four-clip stance study, slip fell on every clip (median reduction $44.0\%$), but object error rose on three. Tracking SR increased from $43.0\%$ to $56.6\%$ on \texttt{S2} and from $43.8\%$ to $61.7\%$ on \texttt{S3} (Table~\ref{tab:app_gait}). Table~\ref{tab:app_factorial} reports the remaining diagnostics and their evaluation sets, including two optional observations that we leave off by default.

\paragraph{World-Model Accuracy and Failure Diagnosis.}
Across the $12$ frozen clips in Table~\ref{tab:app_wm}, eight-step ($160\,\text{ms}$) object prediction errors range from $1.29$ to $11.43\,\text{cm}$ and contact recall ranges from $0.577$ to $0.956$. Deep pickups (\texttt{t2\_02/03/04}) have errors of $5.85$--$11.43\,\text{cm}$. In \texttt{t2\_02}, the right hip is within $5\%$ of its limit on $46.8$--$50.6\%$ of pre-failure steps. We also observe ankle torque saturation at $0.48$--$0.72\,\text{rad/s}$ and passive-finger deviation (P95 $0.218$--$0.399\,\text{rad}$). On Task~6 a static probe admitted a bottle compressed against the chair ($19.02\,\text{N}$ downward force, $1.47\,\text{N}$ weight, $20.49\,\text{N}$ reaction). The initial protocol had no successes in $2{,}432$ trials. With revised chair geometry and references, SR is $71.8\%$ on $15$ selected episodes. The change in evaluation set prevents attribution to the probe alone.

\section{Outlook and Conclusion}
\label{sec:discussion}

\paragraph{Outlook.}
We are rebuilding the pipeline with GPT-6.3 Astra and plan to open-source it after the refactor. Appendix~\ref{app:limitations} distinguishes this effort from the original implementation evaluated here. Future work will test transfer across embodiments and explore whether the generated trajectories can train visuomotor policies that operate without a reference.

\paragraph{Conclusion.}
\emph{Human, Meta-Human, Humanoid} turns monocular third-person videos into whole-body manipulation demonstrations in simulation. The central idea is to preserve object motion and task-relevant contacts among the body, objects, and environment while allowing the humanoid to adapt its grasp, posture, and foot placement.

A4R improved contact F1 over CARI4D-Wild on InterCap. On $52$ real-world clips, CWBR reduced both hand--object penetration and stance-foot slip relative to HOI-Retarget and EMR. On $12$ fixed references for carrying cartons and mopping floors, the stabilized world-model controller completed $65.9\%$ of trials, compared with $0\%$ for joint PD replay. In the full six-task study, $85$ of $125$ videos yielded whole-body references. Room-specific controllers tracked these references to completion in $76.7\%$ of $10{,}880$ MuJoCo trials. Of all trials, $46.3\%$ also passed the contact and gait checks.

This gap shows why tracking alone is an incomplete measure of demonstration quality. A humanoid can follow the object trajectory even as its feet slip. Scaling data collection from video therefore calls for evaluating both how faithfully the robot reproduces the interaction and how stably it executes the motion.

\section*{AI Use Statement}
We use vision-capable coding agents to inspect diagnostic renders, identify geometric or contact errors, and revise room specifications under numerical clearance checks (Section~\ref{sec:metahuman} and Appendix~\ref{app:metahuman}). AI tools also assisted with programming, manuscript editing, typesetting, and figure-generation scripts. The authors take responsibility for the methods, results, and text of this report.

\section*{Impact Statement}
Generating simulated manipulation data from video may reduce the need for robot access during data collection. Indoor footage and derived room assets can expose bystanders and private spaces. Responsible collection and sharing require informed consent, de-identification, and review of room imagery as well as faces. The simulation results here do not establish hardware safety. Physical deployment would require independent validation of actuation and contact limits under supervision.

\bibliography{references}

@inproceedings{he2024h2o,
  title     = {Learning Human-to-Humanoid Real-Time Whole-Body Teleoperation ({H2O})},
  author    = {He, Tairan and Luo, Zhengyi and Xiao, Wenli and Zhang, Chong and Kitani, Kris and Liu, Changliu and Shi, Guanya},
  booktitle = {IEEE/RSJ International Conference on Intelligent Robots and Systems (IROS)},
  year      = {2024}
}

@inproceedings{he2024omnih2o,
  title     = {{OmniH2O}: Universal and Dexterous Human-to-Humanoid Whole-Body Teleoperation and Learning},
  author    = {He, Tairan and Luo, Zhengyi and He, Xialin and Xiao, Wenli and Zhang, Chong and Zhang, Weinan and Kitani, Kris and Liu, Changliu and Shi, Guanya},
  booktitle = {Conference on Robot Learning (CoRL)},
  year      = {2024}
}

@inproceedings{fu2024humanplus,
  title     = {{HumanPlus}: Humanoid Shadowing and Imitation from Humans},
  author    = {Fu, Zipeng and Zhao, Qingqing and Wu, Qi and Wetzstein, Gordon and Finn, Chelsea},
  booktitle = {Conference on Robot Learning (CoRL)},
  year      = {2024}
}

@inproceedings{ze2025twist,
  title     = {{TWIST}: Teleoperated Whole-Body Imitation System},
  author    = {Ze, Yanjie and Chen, Zixuan and Ara{\'u}jo, Jo{\~a}o Pedro and Cao, Zi-ang and Peng, Xue Bin and Wu, Jiajun and Liu, C. Karen},
  booktitle = {Conference on Robot Learning (CoRL)},
  year      = {2025}
}

@inproceedings{oneill2024oxe,
  title     = {Open {X}-Embodiment: Robotic Learning Datasets and {RT-X} Models},
  author    = {O'Neill, Abby and Rehman, Abdul and Maddukuri, Abhiram and Gupta, Abhishek and Padalkar, Abhishek and Lee, Abraham and Pooley, Acorn and Gupta, Agrim and Mandlekar, Ajay and Jain, Ajinkya and others},
  booktitle = {IEEE International Conference on Robotics and Automation (ICRA)},
  year      = {2024}
}

@inproceedings{khazatsky2024droid,
  title     = {{DROID}: A Large-Scale In-The-Wild Robot Manipulation Dataset},
  author    = {Khazatsky, Alexander and Pertsch, Karl and Nair, Suraj and Balakrishna, Ashwin and Dasari, Sudeep and Karamcheti, Siddharth and Nasiriany, Soroush and Srirama, Mohan Kumar and Chen, Lawrence Yunliang and Ellis, Kirsty and others},
  booktitle = {Robotics: Science and Systems (RSS)},
  year      = {2024}
}

@inproceedings{bu2025agibotworld,
  title     = {{AgiBot} World Colosseo: A Large-Scale Manipulation Platform for Scalable and Intelligent Embodied Systems},
  author    = {Bu, Qingwen and Cai, Jisong and Chen, Li and Cui, Xiuqi and Ding, Yan and Feng, Siyuan and Gao, Shenyuan and He, Xindong and Huang, Xu and Jiang, Shu and others},
  booktitle = {IEEE/RSJ International Conference on Intelligent Robots and Systems (IROS)},
  note      = {arXiv:2503.06669},
  year      = {2025}
}

@inproceedings{grauman2022ego4d,
  title     = {{Ego4D}: Around the World in 3,000 Hours of Egocentric Video},
  author    = {Grauman, Kristen and Westbury, Andrew and Byrne, Eugene and Chavis, Zachary and Furnari, Antonino and Girdhar, Rohit and Hamburger, Jackson and Jiang, Hao and Liu, Miao and Liu, Xingyu and others},
  booktitle = {IEEE/CVF Conference on Computer Vision and Pattern Recognition (CVPR)},
  pages     = {18973--18990},
  year      = {2022}
}

@inproceedings{kareer2025egomimic,
  title     = {{EgoMimic}: Scaling Imitation Learning via Egocentric Video},
  author    = {Kareer, Simar and Patel, Dhruv and Punamiya, Ryan and Mathur, Pranay and Cheng, Shuo and Wang, Chen and Hoffman, Judy and Xu, Danfei},
  booktitle = {IEEE International Conference on Robotics and Automation (ICRA)},
  year      = {2025}
}

@inproceedings{grauman2024egoexo4d,
  title     = {{Ego-Exo4D}: Understanding Skilled Human Activity from First- and Third-Person Perspectives},
  author    = {Grauman, Kristen and Westbury, Andrew and Torresani, Lorenzo and Kitani, Kris and Malik, Jitendra and Afouras, Triantafyllos and Ashutosh, Kumar and Baiyya, Vijay and Bansal, Siddhant and Boote, Bikram and others},
  booktitle = {IEEE/CVF Conference on Computer Vision and Pattern Recognition (CVPR)},
  year      = {2024}
}

@inproceedings{ma2024eureka,
  title     = {Eureka: Human-Level Reward Design via Coding Large Language Models},
  author    = {Ma, Yecheng Jason and Liang, William and Wang, Guanzhi and Huang, De-An and Bastani, Osbert and Jayaraman, Dinesh and Zhu, Yuke and Fan, Linxi and Anandkumar, Anima},
  booktitle = {International Conference on Learning Representations (ICLR)},
  year      = {2024}
}

@inproceedings{wang2024robogen,
  title     = {{RoboGen}: Towards Unleashing Infinite Data for Automated Robot Learning via Generative Simulation},
  author    = {Wang, Yufei and Xian, Zhou and Chen, Feng and Wang, Tsun-Hsuan and Wang, Yian and Fragkiadaki, Katerina and Erickson, Zackory and Held, David and Gan, Chuang},
  booktitle = {International Conference on Machine Learning (ICML)},
  year      = {2024}
}

@article{peng2018deepmimic,
  title   = {{DeepMimic}: Example-Guided Deep Reinforcement Learning of Physics-Based Character Skills},
  author  = {Peng, Xue Bin and Abbeel, Pieter and Levine, Sergey and van de Panne, Michiel},
  journal = {ACM Transactions on Graphics (SIGGRAPH)},
  volume  = {37},
  number  = {4},
  pages   = {1--14},
  year    = {2018}
}

@article{peng2021amp,
  title   = {{AMP}: Adversarial Motion Priors for Stylized Physics-Based Character Control},
  author  = {Peng, Xue Bin and Ma, Ze and Abbeel, Pieter and Levine, Sergey and Kanazawa, Angjoo},
  journal = {ACM Transactions on Graphics (SIGGRAPH)},
  volume  = {40},
  number  = {4},
  pages   = {1--20},
  year    = {2021}
}

@inproceedings{allshire2025videomimic,
  title     = {Visual Imitation Enables Contextual Humanoid Control ({VideoMimic})},
  author    = {Allshire, Arthur and Choi, Hongsuk and Zhang, Junyi and McAllister, David and Zhang, Anthony and Kim, Chung Min and Darrell, Trevor and Abbeel, Pieter and Malik, Jitendra and Kanazawa, Angjoo},
  booktitle = {Conference on Robot Learning (CoRL)},
  note      = {Best Student Paper Award},
  year      = {2025}
}

@inproceedings{xu2025intermimic,
  title     = {{InterMimic}: Towards Universal Whole-Body Control for Physics-Based Human-Object Interactions},
  author    = {Xu, Sirui and Ling, Hung Yu and Wang, Yu-Xiong and Gui, Liang-Yan},
  booktitle = {IEEE/CVF Conference on Computer Vision and Pattern Recognition (CVPR)},
  year      = {2025}
}

@inproceedings{johannink2019residual,
  title     = {Residual Reinforcement Learning for Robot Control},
  author    = {Johannink, Tobias and Bahl, Shikhar and Nair, Ashvin and Luo, Jianlan and Kumar, Avinash and Loskyll, Matthias and Ojea, Juan Aparicio and Solowjow, Eugen and Levine, Sergey},
  booktitle = {IEEE International Conference on Robotics and Automation (ICRA)},
  year      = {2019}
}

@inproceedings{pavlakos2019smplx,
  title     = {Expressive Body Capture: {3D} Hands, Face, and Body from a Single Image ({SMPL-X})},
  author    = {Pavlakos, Georgios and Choutas, Vasileios and Ghorbani, Nima and Bolkart, Timo and Osman, Ahmed A. A. and Tzionas, Dimitrios and Black, Michael J.},
  booktitle = {IEEE/CVF Conference on Computer Vision and Pattern Recognition (CVPR)},
  pages     = {10975--10985},
  year      = {2019}
}

@article{romero2017mano,
  title   = {Embodied Hands: Modeling and Capturing Hands and Bodies Together ({MANO})},
  author  = {Romero, Javier and Tzionas, Dimitrios and Black, Michael J.},
  journal = {ACM Transactions on Graphics (SIGGRAPH Asia)},
  volume  = {36},
  number  = {6},
  pages   = {245:1--245:17},
  year    = {2017}
}

@article{araujo2025gmr,
  title   = {Retargeting Matters: General Motion Retargeting for Humanoid Motion Tracking},
  author  = {Ara{\'u}jo, Jo{\~a}o Pedro and Ze, Yanjie and Xu, Pei and Wu, Jiajun and Liu, C. Karen},
  journal = {arXiv preprint arXiv:2510.02252},
  year    = {2025}
}

@inproceedings{yang2026omniretarget,
  title     = {{OmniRetarget}: Interaction-Preserving Data Generation for Humanoid Whole-Body Loco-Manipulation and Scene Interaction},
  author    = {Yang, Lujie and Huang, Xiaoyu and Wu, Zhen and Kanazawa, Angjoo and Abbeel, Pieter and Sferrazza, Carmelo and Liu, C. Karen and Duan, Rocky and Shi, Guanya},
  booktitle = {IEEE International Conference on Robotics and Automation (ICRA)},
  note      = {Best Conference Paper Award; arXiv:2509.26633},
  year      = {2026}
}

@article{lu2026emr,
  title   = {{EMR}: Efficient and High-Fidelity Motion Retargeting for Humanoids and Dexterous Hands},
  author  = {Lu, Zuxing and Sun, Jinyi and Zhou, Han and Sun, Changyin and Zuo, Xingxing},
  journal = {arXiv preprint arXiv:2612.03948},
  year    = {2026}
}

@article{shin2026hoiretarget,
  title   = {{HOI-Retarget}: Contact-Centric Retargeting for Human-Object Interaction},
  author  = {Shin, Jihwan and L{\'o}pez Escoriza, Adri{\`a} and He, Junzhe and Heyrman, Matthias and Hutter, Marco},
  journal = {arXiv preprint arXiv:2609.34674},
  year    = {2026}
}

@inproceedings{cheng2024exbody,
  title     = {Expressive Whole-Body Control for Humanoid Robots},
  author    = {Cheng, Xuxin and Ji, Yandong and Chen, Junming and Yang, Ruihan and Yang, Ge and Wang, Xiaolong},
  booktitle = {Robotics: Science and Systems (RSS)},
  year      = {2024}
}

@inproceedings{he2025asap,
  title     = {{ASAP}: Aligning Simulation and Real-World Physics for Learning Agile Humanoid Whole-Body Skills},
  author    = {He, Tairan and Gao, Jiawei and Xiao, Wenli and Zhang, Yuanhang and Wang, Zi and Wang, Jiashun and Luo, Zhengyi and He, Guanqi and Sobanbabu, Nikhil and Pan, Chaoyi and Yi, Zeji and Qu, Guannan and Kitani, Kris and Hodgins, Jessica and Fan, Linxi and Zhu, Yuke and Liu, Changliu and Shi, Guanya},
  booktitle = {Robotics: Science and Systems (RSS)},
  year      = {2025}
}

@inproceedings{liao2026supermimic,
  title     = {{SuperMimic}: Scaling Humanoid Whole-Body Control with One Differentiable World Model},
  author    = {Liao, Qiayuan and Shao, Yiyang and Long, Junfeng and Zakka, Kevin and Horowitz, Roberto and Abbeel, Pieter and Sreenath, Koushil},
  booktitle = {Conference on Robot Learning (CoRL)},
  note      = {arXiv:2610.28480},
  year      = {2026}
}

@inproceedings{xu2022shac,
  title     = {Accelerated Policy Learning with Parallel Differentiable Simulation ({SHAC})},
  author    = {Xu, Jie and Makoviychuk, Viktor and Narang, Yashraj and Ramos, Fabio and Matusik, Wojciech and Garg, Animesh and Macklin, Miles},
  booktitle = {International Conference on Learning Representations (ICLR)},
  year      = {2022}
}

@inproceedings{todorov2012mujoco,
  title     = {{MuJoCo}: A Physics Engine for Model-Based Control},
  author    = {Todorov, Emanuel and Erez, Tom and Tassa, Yuval},
  booktitle = {IEEE/RSJ International Conference on Intelligent Robots and Systems (IROS)},
  year      = {2012}
}

@inproceedings{huang2022intercap,
  title     = {{InterCap}: Joint Markerless {3D} Tracking of Humans and Objects in Interaction},
  author    = {Huang, Yinghao and Taheri, Omid and Black, Michael J. and Tzionas, Dimitrios},
  booktitle = {DAGM German Conference on Pattern Recognition (GCPR)},
  year      = {2022}
}

@inproceedings{xie2026cari4d,
  title     = {{CARI4D}: Category Agnostic {4D} Reconstruction of Human-Object Interaction},
  author    = {Xie, Xianghui and Wen, Bowen and Chang, Yan and Rabeti, Hesam and Li, Jiefeng and Yuan, Ye and Pons-Moll, Gerard and Birchfield, Stan},
  booktitle = {IEEE/CVF Conference on Computer Vision and Pattern Recognition (CVPR)},
  note      = {arXiv:2512.11988},
  year      = {2026}
}

@inproceedings{lepert2025phantom,
  title     = {Phantom: Training Robots Without Robots Using Only Human Videos},
  author    = {Lepert, Marion and Fang, Jiaying and Bohg, Jeannette},
  booktitle = {Conference on Robot Learning (CoRL)},
  note      = {arXiv:2503.00779},
  year      = {2025}
}

@article{weng2025hdmi,
  title   = {{HDMI}: Learning Interactive Humanoid Whole-Body Control from Human Videos},
  author  = {Weng, Haoyang and Li, Yitang and Sobanbabu, Nikhil and Wang, Zihan and Luo, Zhengyi and He, Tairan and Ramanan, Deva and Shi, Guanya},
  journal = {arXiv preprint arXiv:2509.16757},
  year    = {2025}
}

@inproceedings{ye2023slahmr,
  title     = {Decoupling Human and Camera Motion from Videos in the Wild ({SLAHMR})},
  author    = {Ye, Vickie and Pavlakos, Georgios and Malik, Jitendra and Kanazawa, Angjoo},
  booktitle = {IEEE/CVF Conference on Computer Vision and Pattern Recognition (CVPR)},
  year      = {2023}
}

@inproceedings{shin2024wham,
  title     = {{WHAM}: Reconstructing World-Grounded Humans with Accurate {3D} Motion},
  author    = {Shin, Soyong and Kim, Juyong and Halilaj, Eni and Black, Michael J.},
  booktitle = {IEEE/CVF Conference on Computer Vision and Pattern Recognition (CVPR)},
  year      = {2024}
}

@inproceedings{fan2024hold,
  title     = {{HOLD}: Category-Agnostic {3D} Reconstruction of Interacting Hands and Objects from Video},
  author    = {Fan, Zicong and Parelli, Maria and Kadoglou, Maria Eleni and Chen, Xu and Kocabas, Muhammed and Black, Michael J. and Hilliges, Otmar},
  booktitle = {IEEE/CVF Conference on Computer Vision and Pattern Recognition (CVPR)},
  year      = {2024}
}

@inproceedings{yang2024holodeck,
  title     = {Holodeck: Language Guided Generation of {3D} Embodied {AI} Environments},
  author    = {Yang, Yue and Sun, Fan-Yun and Weihs, Luca and VanderBilt, Eli and Herrasti, Alvaro and Han, Winson and Wu, Jiajun and Haber, Nick and Krishna, Ranjay and Liu, Lingjie and Callison-Burch, Chris and Yatskar, Mark and Kembhavi, Aniruddha and Clark, Christopher},
  booktitle = {IEEE/CVF Conference on Computer Vision and Pattern Recognition (CVPR)},
  year      = {2024}
}

@inproceedings{gleicher1998retargetting,
  title     = {Retargetting Motion to New Characters},
  author    = {Gleicher, Michael},
  booktitle = {Proceedings of the 25th Annual Conference on Computer Graphics and Interactive Techniques (SIGGRAPH)},
  year      = {1998}
}

@article{ho2010spatial,
  title   = {Spatial Relationship Preserving Character Motion Adaptation},
  author  = {Ho, Edmond S. L. and Komura, Taku and Tai, Chiew-Lan},
  journal = {ACM Transactions on Graphics (SIGGRAPH)},
  volume  = {29},
  number  = {4},
  pages   = {33:1--33:8},
  year    = {2010}
}

@inproceedings{handa2020dexpilot,
  title     = {{DexPilot}: Vision-Based Teleoperation of Dexterous Robotic Hand-Arm System},
  author    = {Handa, Ankur and Van Wyk, Karl and Yang, Wei and Liang, Jacky and Chao, Yu-Wei and Wan, Qian and Birchfield, Stan and Ratliff, Nathan D. and Fox, Dieter},
  booktitle = {IEEE International Conference on Robotics and Automation (ICRA)},
  year      = {2020}
}

@inproceedings{qin2023anyteleop,
  title     = {{AnyTeleop}: A General Vision-Based Dexterous Robot Arm-Hand Teleoperation System},
  author    = {Qin, Yuzhe and Yang, Wei and Huang, Binghao and Van Wyk, Karl and Su, Hao and Wang, Xiaolong and Chao, Yu-Wei and Fox, Dieter},
  booktitle = {Robotics: Science and Systems (RSS)},
  year      = {2023}
}

@inproceedings{li2025maniptrans,
  title     = {{ManipTrans}: Efficient Dexterous Bimanual Manipulation Transfer via Residual Learning},
  author    = {Li, Kailin and Li, Puhao and Liu, Tengyu and Li, Yuyang and Huang, Siyuan},
  booktitle = {IEEE/CVF Conference on Computer Vision and Pattern Recognition (CVPR)},
  year      = {2025}
}

@inproceedings{zhao2026dexmachina,
  title     = {{DexMachina}: Functional Retargeting for Bimanual Dexterous Manipulation},
  author    = {Mandi, Zhao and Hou, Yifan and Fox, Dieter and Narang, Yashraj and Mandlekar, Ajay and Song, Shuran},
  booktitle = {International Conference on Machine Learning (ICML)},
  note      = {arXiv:2505.24853},
  year      = {2026}
}

@article{pan2025spider,
  title   = {{SPIDER}: Scalable Physics-Informed Dexterous Retargeting},
  author  = {Pan, Chaoyi and Wang, Changhao and Qi, Haozhi and Urain, Julen and Liu, Zixi and Bharadhwaj, Homanga and Sharma, Akash and Wu, Tingfan and Shi, Guanya and Malik, Jitendra and Hogan, Francois},
  journal = {arXiv preprint arXiv:2511.09484},
  year    = {2025}
}

@inproceedings{luo2023phc,
  title     = {Perpetual Humanoid Control for Real-Time Simulated Avatars ({PHC})},
  author    = {Luo, Zhengyi and Cao, Jinkun and Winkler, Alexander and Kitani, Kris and Xu, Weipeng},
  booktitle = {IEEE/CVF International Conference on Computer Vision (ICCV)},
  year      = {2023}
}

@article{tessler2024maskedmimic,
  title   = {{MaskedMimic}: Unified Physics-Based Character Control Through Masked Motion Inpainting},
  author  = {Tessler, Chen and Guo, Yunrong and Nabati, Ofir and Chechik, Gal and Peng, Xue Bin},
  journal = {ACM Transactions on Graphics (SIGGRAPH Asia)},
  volume  = {43},
  number  = {6},
  year    = {2024}
}

@article{liao2026beyondmimic,
  title   = {{BeyondMimic}: From Motion Tracking to Versatile Humanoid Control via Guided Diffusion},
  author  = {Liao, Qiayuan and Truong, Takara E. and Huang, Xiaoyu and Gao, Yuman and Tevet, Guy and Sreenath, Koushil and Liu, C. Karen},
  journal = {Science Robotics},
  volume  = {11},
  number  = {117},
  pages   = {eadx8924},
  year    = {2026}
}

@article{wang2023physhoi,
  title   = {{PhysHOI}: Physics-Based Imitation of Dynamic Human-Object Interaction},
  author  = {Wang, Yinhuai and Lin, Jing and Zeng, Ailing and Luo, Zhengyi and Zhang, Jian and Zhang, Lei},
  journal = {arXiv preprint arXiv:2312.04393},
  year    = {2023}
}

@article{hafner2025dreamerv3,
  title   = {Mastering Diverse Control Tasks Through World Models ({DreamerV3})},
  author  = {Hafner, Danijar and Pasukonis, Jurgis and Ba, Jimmy and Lillicrap, Timothy},
  journal = {Nature},
  volume  = {640},
  number  = {8059},
  pages   = {647--653},
  year    = {2025}
}

@inproceedings{hansen2024tdmpc2,
  title     = {{TD-MPC2}: Scalable, Robust World Models for Continuous Control},
  author    = {Hansen, Nicklas and Su, Hao and Wang, Xiaolong},
  booktitle = {International Conference on Learning Representations (ICLR)},
  year      = {2024}
}

@inproceedings{georgiev2025pwm,
  title     = {{PWM}: Policy Learning with Multi-Task World Models},
  author    = {Georgiev, Ignat and Giridhar, Varun and Hansen, Nicklas and Garg, Animesh},
  booktitle = {International Conference on Learning Representations (ICLR)},
  year      = {2025}
}

@article{wei2022coacd,
  title   = {Approximate Convex Decomposition for {3D} Meshes with Collision-Aware Concavity and Tree Search},
  author  = {Wei, Xinyue and Liu, Minghua and Ling, Zhan and Su, Hao},
  journal = {ACM Transactions on Graphics},
  volume  = {41},
  number  = {4},
  pages   = {42:1--42:18},
  year    = {2022},
  doi     = {10.1145/3528223.3530103}
}

@article{ren2026c2dex,
  title   = {{C2Dex: Contact-Consistent Reconstruction and Retargeting for Dexterous Manipulation from Monocular Video}},
  author  = {Ren, Jie and Jiang, Zhehao and Yang, Yinhong and Jia, Haorui and Jiang, Han and Li, Ben and Yao, Yao and Lin, Cheng and Shen, Qiu and Bing, Zhenshan and Long, Xiao-Xiao and Cao, Xun},
  journal = {arXiv preprint arXiv:2608.07045},
  year    = {2026}
}

@article{tsui2026wholedex,
  title   = {{WholeDex: Hand Pose as an Interface for Whole-Body Dexterous Interaction Generation from Human Videos}},
  author  = {Tsui, Hok Wai and Wang, Yinhuai and Tan, Ping},
  journal = {arXiv preprint arXiv:2612.13359},
  year    = {2026}
}

@article{taouil2026embody,
  title   = {{EMBODY: From Egocentric Human Demonstrations to Whole-Body Humanoid Loco-Manipulation}},
  author  = {Taouil, Ilyass and Li, Jim Yun-Jin and Girgin, Tuba and Schoellig, Angela and Dai, Angela and Khadiv, Majid},
  journal = {arXiv preprint arXiv:2612.10702},
  year    = {2026}
}

@article{sun2026dexweave,
  title   = {{DexWeave: Learning Dexterous Humanoid Loco-Manipulation from Human Demonstrations}},
  author  = {Sun, Naichuan and Shen, Haotian and Zhang, Yizhang and Feng, Luying and Wang, Haoze and Xiangli, Yuanbo and Jin, Yaochu and Liu, Peidong},
  journal = {arXiv preprint arXiv:2609.34724},
  year    = {2026}
}

@article{wang2026dexify,
  title   = {{Dexify: Dexterous Hand-Object Retargeting Made Easy with a Differentiable World Model}},
  author  = {Wang, Tenghui and Song, Kaiwen and Ren, Kerui and Yang, Xijie and Wang, Xinzhe and Miao, Xingyu and Xiangli, Yuanbo and Lu, Tao and Yu, Mulin and Gao, Feng},
  journal = {arXiv preprint arXiv:2611.41056},
  year    = {2026}
}

@article{yang2026contactwm,
  title   = {{Contact as a Unified World-Model Interface for Humanoid Whole-Body Interaction}},
  author  = {Yang, Yifei and Hou, Yueyue and Xu, Cheng and Zhang, Zhexin and Wu, Zhixin and Xu, Yangyang and Li, Jiannan and He, Shengfeng},
  journal = {arXiv preprint arXiv:2612.12429},
  year    = {2026}
}

@article{chen2026reenact,
  title   = {{Re-enact, Don't Reconstruct: Compiling Human Videos into Physically Grounded Humanoid Data}},
  author  = {Chen, Zhuo and Yang, Yuyu and Zhang, Heyang and Li, Chengkun and Li, Chenglei and Ren, Zhongxing and Lei, Haoyu and Ding, Ling and Gu, Yi and Su, Peng and Pan, Jin},
  journal = {arXiv preprint arXiv:2612.01632},
  year    = {2026}
}

@article{li2026dexic,
  title   = {{DexIC: Dexterous Humanoid Agile Object Interaction Control and Skill Composition via World Models}},
  author  = {Li, Dongting and Tao, Shilong and Zhang, Tianyi and Hu, Jie and Ye, Zipeng and Xie, Yuchen},
  journal = {arXiv preprint arXiv:2612.01123},
  year    = {2026}
}

@inproceedings{xie2025intertrack,
  title     = {{InterTrack}: Tracking Human Object Interaction without Object Templates},
  author    = {Xie, Xianghui and Lenssen, Jan Eric and Pons-Moll, Gerard},
  booktitle = {International Conference on 3D Vision (3DV)},
  pages     = {1427--1439},
  year      = {2025}
}

@inproceedings{xue2026rhino,
  title     = {{RHINO}: Reconstructing Human Interactions with Novel Objects from Monocular Videos},
  author    = {Xue, Lixin and Zheng, Chengwei and Paschalidis, Georgios and Guo, Chen and Kaufmann, Manuel and Zarate, Juan and Tzionas, Dimitrios},
  booktitle = {IEEE/CVF Conference on Computer Vision and Pattern Recognition (CVPR)},
  year      = {2026}
}

@article{kim2026hari4d,
  title   = {{HARI4D}: Hand-Articulation Aware {4D} Reconstruction of Human-Object Interaction},
  author  = {Kim, Semin and Xie, Xianghui and Li, Chuqiao and Kim, Jongyoo and Pons-Moll, Gerard},
  journal = {arXiv preprint arXiv:2611.32932},
  year    = {2026}
}
\bibliographystyle{icml2027}

\newpage
\appendix
\onecolumn

\section{Related Work Positioning and Hardware Specification}
\label{app:related_hw}

\subsection{Comparative Positioning Against Related Frameworks}

Table~\ref{tab:app_related_pos} distinguishes retargeting capabilities from downstream simulation results.

\begin{table}[htbp]
  \caption{\textbf{Comparison of retargeting and video-to-humanoid frameworks.} A check mark indicates support, $\triangle$ indicates partial support, and a dash indicates no reported evaluation in that setting.}
  \label{tab:app_related_pos}
  \centering
  \setlength{\tabcolsep}{4pt}
  \resizebox{\textwidth}{!}{%
  \begin{tabular}{@{}llccccc@{}}
    \toprule
    \textbf{Method} & \textbf{Input} & \makecell{\textbf{Five-finger}\\\textbf{motion}} & \makecell{\textbf{Bipedal}\\\textbf{balance}} & \makecell{\textbf{Indoor}\\\textbf{obstacles}} & \makecell{\textbf{Free-object}\\\textbf{dynamics}} & \makecell{\textbf{Closed-loop}\\\textbf{simulation}} \\
    \midrule
    InterMimic~\cite{xu2025intermimic} & Multi-camera MoCap & $\checkmark$ & $\checkmark$ & --- & $\checkmark$ & $\checkmark$ \\
    VideoMimic~\cite{allshire2025videomimic} & Monocular video & --- & $\checkmark$ & $\checkmark$ (terrain/furn.) & --- & $\checkmark$ \\
    HDMI~\cite{weng2025hdmi} & Monocular video & --- (wrist) & $\checkmark$ & $\triangle$ & $\checkmark$ & $\checkmark$ \\
    OmniRetarget~\cite{yang2026omniretarget} & MoCap / kinematic & --- & $\checkmark$ & $\checkmark$ & $\checkmark$ & $\checkmark$ (RL) \\
    EMR~\cite{lu2026emr} & MoCap / kinematic & $\checkmark$ & --- & --- & --- & $\triangle$ (locomotion) \\
    HOI-Retarget~\cite{shin2026hoiretarget} & MoCap / video & $\triangle$ (palms) & $\triangle$ (stance) & --- & $\triangle$ (refined) & $\checkmark$ (RL) \\
    \makecell[l]{ManipTrans / DexMachina\\\cite{li2025maniptrans,zhao2026dexmachina}} & MoCap / hand video & $\checkmark$ & --- & --- & $\checkmark$ & $\checkmark$ \\
    SPIDER~\cite{pan2025spider} & MoCap / VR / video & $\checkmark$ & $\checkmark$ & $\triangle$ & $\checkmark$ & $\checkmark$ (MPC) \\
    \midrule
    \textbf{Human, Meta-Human, Humanoid (ours)} & \textbf{Third-person RGB} & $\mathbf{\checkmark}$ & $\mathbf{\checkmark}$ & \textbf{$\checkmark$ (audited)} & $\mathbf{\checkmark}$ & \textbf{$\checkmark$ (MuJoCo)} \\
    \bottomrule
  \end{tabular}}
  \par\smallskip
  \begin{minipage}{\textwidth}\footnotesize
  HOI-Retarget models palm contacts and evaluates downstream dynamic refinement. EMR uses foot-placement targets without an explicit balance constraint and evaluates closed-loop policies for locomotion.
  \end{minipage}
\end{table}

\subsection{Target Humanoid Platform Specification (AgiBot A3 Ultra)}

All humanoid experiments in Section~\ref{sec:experiments} use a simulated \textbf{AgiBot A3 Ultra} humanoid: $1$ floating base plus $63$ hinge joints ($12$ leg, $3$ waist, $2$ neck, $14$ arm, $32$ finger), of which \textbf{$51$ are actuated} and \textbf{$12$ are mechanically coupled passive finger joints} ($n_q / n_v = 70 / 69$, or $77 / 75$ with a free rigid object; total mass $60.01\,\text{kg}$). Writing hand angles as $q_{\text{hand}} = C u + o$ ($u \in \mathbb{R}^{20}$, $C \in \mathbb{R}^{32 \times 20}$), optimizing directly in active coordinates $u$ guarantees exact $0.0\,\text{rad}$ passive linkage satisfaction across all kinematic trajectories. Table~\ref{tab:app_hw} summarizes joint ranges, peak efforts, velocity limits, and exact passive mimic ratios (identical left and right: Thumb PIP / DIP coupled to Thumb MCP at $1.330 / 1.300$; Index, Middle, Ring, and Pinky DIP coupled to respective PIP at $1.097$).

\begin{table}[htbp]
  \caption{\textbf{AgiBot A3 Ultra joint limits, peak efforts, and derived proportional stiffness gains} ($k_p = \tau_{\max}/\Delta$ with $\Delta = 0.50\,\text{rad}$ body and $0.15\,\text{rad}$ fingers).}
  \label{tab:app_hw}
  \centering
  \resizebox{\textwidth}{!}{%
  \begin{tabular}{@{}llccc@{}}
    \toprule
    \textbf{Joint Group (L/R unless noted)} & \textbf{Range (rad)} & \textbf{Effort $\tau_{\max}$ (N$\cdot$m)} & \textbf{Max Vel.\ (rad/s)} & \textbf{Derived $k_p$ (N$\cdot$m/rad)} \\
    \midrule
    Hip pitch / roll / yaw & $-2.51..2.93$ / $-0.52..1.48$ (L) / $\pm 2.72$ & 220 & 12.04 & 440.0 \\
    Knee & $-0.122..2.531$ & 320 & 14.66 & 640.0 \\
    Ankle pitch / roll & $-0.908..0.524$ / $\pm 0.349$ & 118.2 / 54.75 & 10.80 / 19.37 & 236.4 / 109.5 \\
    Waist yaw / roll / pitch & $\pm 2.618$ / $\pm 0.349$ / $-0.489..0.419$ & 220 / 46 / 118 & 12.04 / 22.70 / 9.25 & 440.0 / 92.0 / 236.0 \\
    Head yaw / pitch & $\pm 1.047$ / $-0.436..0.262$ & 6 & 12.78 & 12.0 \\
    Shoulder pitch / roll & $\pm 2.880$ / $-0.087..2.618$ (L) & 60 & 13.61 & 120.0 \\
    Shoulder yaw / elbow / wrist roll & $\pm 2.793$ / $-0.960..1.745$ / $\pm 2.793$ & 24 & 15.71 & 48.0 \\
    Wrist pitch / yaw & $\pm 1.623$ & 6 & 12.78 & 12.0 \\
    Thumb roll / abd / MCP (active) & $-1.12..0.03$ / $-0.05..1.64$ / $-0.84..0$ (L) & 0.784 / 0.588 / 1.764 & 8.73 / 11.64 / 3.88 & 5.23 / 3.92 / 11.76 \\
    Index / ring / pinky abd (active) & $0..0.164$ / $-0.169..0$ / $-0.185..0$ (L) & 1.863 / 2.766 / 3.393 & 2.20 / 1.48 / 1.21 & 12.42 / 18.44 / 22.62 \\
    Index / mid / ring / pinky PIP (active) & $0..1.484$ & 1.764 & 3.88 & 11.76 \\
    Thumb PIP, DIP \& Finger DIP (passive) & $-1.134..0$ (L) / $0..1.754$ & --- (coupled) & 3.88 & --- \\
    \bottomrule
  \end{tabular}}
\end{table}

\section{Meta-Human Execution Graph, Dual-Layer Audits, and Full InterCap Results}
\label{app:metahuman}

\subsection{Two-Phase Agent-Guided Meta-Human Architecture}

\begin{figure}[htbp]
  \centering
  \includegraphics[width=\textwidth]{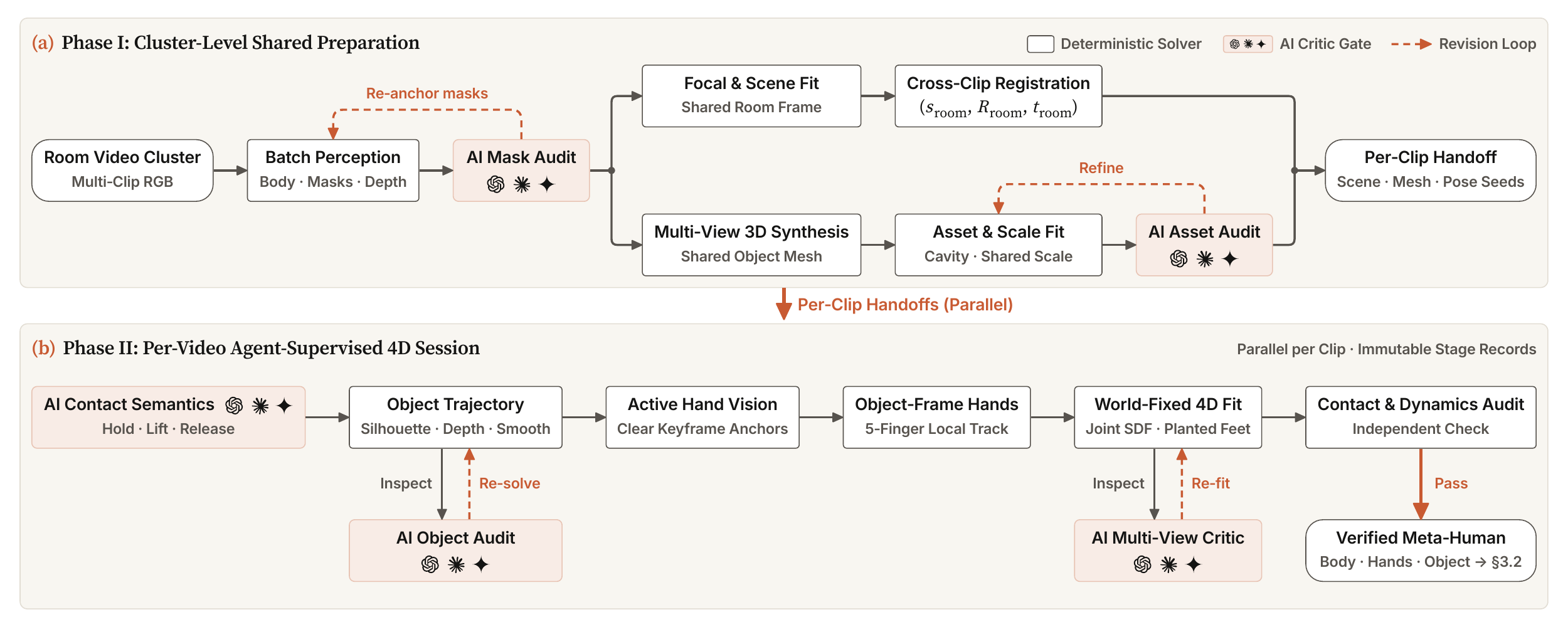}
  \caption{\textbf{Complete two-phase Meta-Human reconstruction execution graph.} (a) Phase~I performs cluster-level shared preparation once per room, distinguishing deterministic visual-geometry solvers from AI visual critic gates and dashed revision loops. (b) Phase~II executes parallel per-video agent-supervised 4D sessions with immutable stage records before handing verified trajectories to Section~\ref{sec:retarget}.}
  \label{fig:app_metahuman_flow}
\end{figure}

Figure~\ref{fig:app_metahuman_flow} details the complete two-phase execution graph underlying Section~\ref{sec:metahuman}. Phase~I runs once per room cluster using foundation perception models (\texttt{Human3R}, \texttt{SAM~3}, \texttt{Depth Anything~3}, \texttt{MoGe3}) and multi-view 3D object synthesis (\texttt{Hunyuan3D-2mv}), pairing deterministic numerical solvers with vision-capable AI critic gates (\texttt{AI Mask Audit}, \texttt{AI Asset Audit}) and bounded revision loops. Phase~II executes parallel per-video 4D sessions writing immutable stage records so upstream edits invalidate only affected downstream steps, anchoring articulated five-finger hand estimation (\texttt{HaMeR} / \texttt{AnyHand}) in the accepted object's local frame before world-fixed joint SDF fitting. Appendix~\ref{app:tokens} reports per-clip token usage for Phase~II and the full pipeline.

\paragraph{Evidence for hand tracking.}
Phase~II separates contact timing from pose estimation. By default, we enlarge crops of the source frames by interpolation. A clear view within a hold can inform its shape even when the transition itself is blurred. For a single change bracketed by visible, distinct states, the agent narrows the interval by bisection and checks neighboring frames. Gradual slides and repeated changes require inspecting the intervening frames.

The sequence solver weights image joints, wrist orientation, and finger articulation by their reliability. With default weights, the solver assigns each reading a variance of $\sigma_0^2+d_{\mathrm{time}}^2+d_{\mathrm{model}}^2$, where $\sigma_0$ is a noise floor and the two distances measure disagreement with neighboring frames and, when available, other estimators. If the wrist is hidden, a visible forearm can constrain its projected position. Short or ambiguous forearm observations contribute no such constraint. When multiple contact interpretations remain plausible, the implementation can compare geometrically feasible fits using visible forearm evidence and wrist continuity.

\subsection{Dual-Layer Room Parameterization and Four-Gate Audit}

Each planar collision panel in the physics layer (MuJoCo group~3) is parameterized by its inward room-facing center $f$, inward unit normal $\hat{n}$, in-plane axes $(u, v)$, half-extents $h$, and outward thickness $\tau$:
\begin{equation}
  c = f - \frac{\tau}{2}\hat{n}, \qquad R = [\,u \;\; v \;\; \hat{n}\,],
  \label{eq:app_panel}
\end{equation}
so the added thickness lies outside the workspace. For a panel with half-extents $h=(h_u,h_v,\tau/2)$, the two geometric checks use the signed distance
\begin{equation}
  \operatorname{sd}(p) = \big\lVert \max(q, 0) \big\rVert_2 + \min\!\big(\max_k q_k,\, 0\big), \qquad q = \big| R^\top (p - c) \big| - h,
  \label{eq:app_obb}
\end{equation}
where the absolute value and the maximum with zero act componentwise. The four checks are (1) human penetration $\le 3\,\text{mm}$ and active-grasp wrist clearance $\ge 22\,\text{mm}$, (2) moving-object penetration $\le 4\,\text{mm}$ and resting gap in $[-10,45]\,\text{mm}$, (3) compilation and a finite two-step GPU simulation, and (4) inspection of multi-view overlays. Table~\ref{tab:app_rooms} reports the available measurements. Visual panels (MuJoCo group~2, zero mass/contact) back-project person-free temporal-median clean plates when at least $62\%$ of a surface lies inside the camera frustum.

\begin{table}[htbp]
  \caption{\textbf{Room geometry and available clearance measurements for seven rooms.} Dashes denote unreported values.}
  \label{tab:app_rooms}
  \centering
  \resizebox{\textwidth}{!}{%
  \begin{tabular}{@{}lcccccc@{}}
    \toprule
    \textbf{Room / Task} & \textbf{Collision Boxes} & \textbf{Visual Geoms} & \textbf{Max Human Pen.\ (mm)} & \textbf{Min Wrist Clear.\ (mm)} & \textbf{Max Obj.\ Pen.\ (mm)} & \textbf{Support / Clearance Status} \\
    \midrule
    Corridor (Task~1, carton) & 3 & 99 & 0.00 & 99.25 & 0.00 & L cab.\ $13.90$; R cab.\ $35.64\,\text{mm}$ ($\checkmark$) \\
    Mop Room (Task~2, mop) & 14 & 241 & 0.00 & 117.27 & 0.00 & Floor-supported ($\checkmark$) \\
    Dorm Corridor A (Task~3, blind case) & 4 & 57 & 0.00 & 93.48 & 0.00 & Floor-supported ($\checkmark$) \\
    Dorm Corridor B (Task~3, blind case) & 7 & 127 & 0.00 & 153.79 & 0.00 & Floor-supported ($\checkmark$) \\
    Table Room (Task~4, chair tucking) & 20 & 158 & 0.00 & 191.31 & 0.00 & Floor / under-table ($\checkmark$) \\
    Closet Corridor (Task~5, $1$-DoF door) & 12 & 183 & 0.00 & 144.51 & 0.00 & Hinged cabinet fixture ($\checkmark$) \\
    Curtained Aisle (Task~6, bottle) & 33 & 450 & --- & --- & --- & Solid oak chair + bin$^*$ \\
    \bottomrule
  \end{tabular}}
  \vspace{2pt}
  \parbox{\textwidth}{\footnotesize$^*$For Task~6 the available $0.00\,\text{mm}$ values describe the retargeted robot's environment and lower-body--object penetration over $15$ clips (Table~\ref{tab:app_retarget_full}). The corresponding human, wrist, and moving-object room measurements are unavailable here.}
\end{table}

\subsection{InterCap Results by Metric and Category}

Tables~\ref{tab:app_intercap_full} and~\ref{tab:app_intercap_cat} report the full set of reconstruction measures, per-category breakdown across all six InterCap object categories, and the matched 6-clip four-way comparison including Semi-Oracle \texttt{CARI4D-ProtoB} (given GT intrinsics, masks, and gender, with generated meshes).

\begin{table}[htbp]
  \caption{\textbf{Detailed reconstruction results on 18 InterCap clips (4,779 frames).} Relative changes use CARI4D-Wild as the baseline. ProtoA also receives ground-truth intrinsics, masks, gender, and scanned meshes.}
  \label{tab:app_intercap_full}
  \centering
  \resizebox{\textwidth}{!}{%
  \begin{tabular}{@{}llccccc@{}}
    \toprule
    \textbf{Group} & \textbf{Metric} & \textbf{Dir} & \textbf{Ours (Blind)} & \textbf{CARI4D-Wild} & \textbf{Rel.\ $\Delta$} & \textit{ProtoA (Oracle)} \\
    \midrule
    \multirow{5}{*}{\textbf{Object 6D \& Joint}}
      & Object Chamfer PA (cm) & $\downarrow$ & \textbf{5.90} & 73.82 & \textbf{$-$92.0\%} & \textit{13.28} \\
      & Combined Chamfer PA (cm) & $\downarrow$ & \textbf{4.80} & 26.35 & \textbf{$-$81.8\%} & \textit{7.66} \\
      & Object Chamfer Cam / First-Frame (cm) & $\downarrow$ & \textbf{10.17 / 8.06} & 75.73 / 74.97 & \textbf{$-$86.6\% / $-$89.2\%} & \textit{16.88 / 17.99} \\
      & Object Rotation Error (sym., deg) & $\downarrow$ & \textbf{36.3} & 57.2 & \textbf{$-$36.4\%} & \textit{49.2} \\
      & Object Scale Error (\%) & $\downarrow$ & \textbf{7.9} & 22.5 & \textbf{$-$64.7\%} & \textit{0.0} \\
    \midrule
    \multirow{6}{*}{\textbf{Contact \& Smooth.}}
      & Contact F1 (Macro / Micro) & $\uparrow$ & \textbf{0.941 / 0.969} & 0.690 / 0.741 & \textbf{+36.4\% / +30.6\%} & \textit{0.897 / 0.876} \\
      & Contact Rate Error (\%) & $\downarrow$ & \textbf{4.0} & 29.4 & \textbf{$-$86.4\%} & \textit{14.8} \\
      & Hold Contact Gap (mm) & $\downarrow$ & \textbf{5.6} & 570.0 & \textbf{$-$99.0\%} & \textit{48.1} \\
      & Max Penetration / Hold-Mean (mm) & $\downarrow$ & \textbf{6.3 / 2.7} & 11.3 / 3.2 & \textbf{$-$44.1\% / $-$17.4\%} & \textit{14.0 / 5.8} \\
      & Penetrating Hand Vertices (\%) & $\downarrow$ & \textbf{0.52} & 1.49 & \textbf{$-$65.0\%} & \textit{3.44} \\
      & Human / Object Jitter ($\text{m/s}^3$) & $\downarrow$ & \textbf{41.9 / 99.8} & 184.6 / 263.9 & \textbf{$-$77.3\% / $-$62.2\%} & \textit{199.9 / 117.3} \\
    \midrule
    \multirow{4}{*}{\textbf{Body \& Hand Pose}}
      & Hand PA-MPJPE (mm) & $\downarrow$ & \textbf{10.9} & 12.5 & \textbf{$-$12.6\%} & \textit{12.3} \\
      & Hand MPJPE 30-Joint (mm) & $\downarrow$ & 40.4 & \textbf{37.5} & $+$7.8\% & \textit{44.9} \\
      & Body PA-MPJPE (mm) & $\downarrow$ & 40.3 & \textbf{30.6} & $+$31.4\% & \textit{36.0} \\
      & Body W-MPJPE Cam / First-Frame (mm) & $\downarrow$ & 267.1 / 143.1 & \textbf{150.5 / 86.4} & $+$77.5\% / $+$65.5\% & \textit{71.6 / 84.6} \\
    \bottomrule
  \end{tabular}}
  \vspace{2pt}
  \parbox{\textwidth}{\footnotesize Mean penetration volume is $24.78\,\text{cm}^3$ for our method and $3.21\,\text{cm}^3$ for Wild. Two chair clips with finger intrusion at the backrest contribute $202.4$ and $211.0\,\text{cm}^3$ individually.}
\end{table}

\begin{table}[htbp]
  \caption{\textbf{InterCap per-category breakdown (3 clips/category) and matched 6-clip 4-way \texttt{ProtoB} comparison.} Pose errors and gaps are in mm, Chamfer distances in cm. Triplets show \textbf{Ours (Blind)} / Wild / \textit{ProtoA}.}
  \label{tab:app_intercap_cat}
  \centering
  \resizebox{\textwidth}{!}{%
  \begin{tabular}{@{}llcccccccc@{}}
    \toprule
    \textbf{Category / Subset} & \textbf{Protocol} & \textbf{PA-MPJPE} $\downarrow$ & \textbf{Hand-MPJPE} $\downarrow$ & \textbf{CD$_{\text{obj}}$ PA} $\downarrow$ & \textbf{CD$_{\text{obj}}$ Cam} $\downarrow$ & \textbf{Scale Err (\%)} $\downarrow$ & \textbf{Contact F1} $\uparrow$ & \textbf{HoldGap (mm)} $\downarrow$ & \textbf{PenMax (mm)} $\downarrow$ \\
    \midrule
    \texttt{chair01} (3) & Ours / Wild / \textit{ProtoA} & 57.5 / \textbf{38.9} / \textit{32.3} & 43.6 / \textbf{36.4} / \textit{33.5} & \textbf{4.85} / 8.86 / \textit{4.37} & \textbf{9.02} / 16.26 / \textit{3.19} & \textbf{7.5} / 13.6 / \textit{0.0} & \textbf{0.940} / 0.872 / \textit{0.888} & \textbf{0.2} / 1.9 / \textit{0.0} & \textbf{15.6} / 24.5 / \textit{14.5} \\
    \texttt{skateboard} (3) & Ours / Wild / \textit{ProtoA} & 36.5 / \textbf{28.3} / \textit{26.9} & 32.8 / \textbf{24.5} / \textit{23.5} & \textbf{5.27} / 5.39 / \textit{4.40} & 10.79 / \textbf{6.35} / \textit{3.31} & \textbf{5.3} / 13.5 / \textit{0.0} & \textbf{1.000} / 1.000 / \textit{1.000} & \textbf{0.0} / 0.0 / \textit{0.0} & \textbf{0.0} / 0.0 / \textit{0.0} \\
    \texttt{stool} (3) & Ours / Wild / \textit{ProtoA} & 40.0 / \textbf{37.6} / \textit{35.4} & 36.2 / 36.2 / \textit{37.0} & \textbf{4.78} / 163.02 / \textit{5.21} & \textbf{8.29} / 161.97 / \textit{3.39} & 8.6 / \textbf{6.1} / \textit{0.0} & \textbf{0.739} / 0.645 / \textit{0.949} & \textbf{19.7} / 1569.5 / \textit{2.8} & \textbf{1.4} / 5.2 / \textit{7.8} \\
    \texttt{suitcase} (3) & Ours / Wild / \textit{ProtoA} & 32.8 / \textbf{28.2} / \textit{24.5} & 45.4 / \textbf{41.1} / \textit{35.1} & \textbf{3.85} / 5.68 / \textit{3.59} & \textbf{7.14} / 7.97 / \textit{3.01} & 11.9 / \textbf{7.8} / \textit{0.0} & 0.963 / \textbf{0.966} / \textit{0.989} & 13.8 / \textbf{3.1} / \textit{0.0} & \textbf{8.4} / 11.7 / \textit{15.6} \\
    \texttt{toolbox} (3) & Ours / Wild / \textit{ProtoA} & 45.2 / \textbf{22.6} / \textit{64.9} & 49.9 / \textbf{44.2} / \textit{94.8} & \textbf{9.09} / 242.12 / \textit{42.02} & \textbf{15.27} / 243.87 / \textit{67.84} & \textbf{5.5} / 72.9 / \textit{0.0} & \textbf{1.000} / 0.000 / \textit{0.735} & \textbf{0.0} / 1731.2 / \textit{235.2} & 6.0 / 0.0$^*$ / \textit{31.4} \\
    \texttt{umbrella} (3) & Ours / Wild / \textit{ProtoA} & 29.5 / \textbf{28.2} / \textit{31.8} & \textbf{34.9} / 42.7 / \textit{45.6} & \textbf{7.54} / 17.86 / \textit{20.07} & \textbf{10.51} / 17.96 / \textit{20.53} & \textbf{8.8} / 20.8 / \textit{0.0} & \textbf{1.000} / 0.655 / \textit{0.822} & \textbf{0.0} / 114.2 / \textit{50.3} & \textbf{6.4} / 26.3 / \textit{15.0} \\
    \midrule
    \multirow{4}{*}{\textbf{Matched 6-Clip}}
      & \textbf{Ours (Blind RGB)} & 37.1 & 37.2 & \textbf{6.49} & \textbf{9.09} & --- & \textbf{0.847} & \textbf{16.3} & \textbf{4.2} \\
      & CARI4D-Wild (Blind) & \textbf{29.9} & \textbf{35.4} & 123.03 & 125.65 & --- & 0.623 & 1101.8 & 14.7 \\
      & \textit{CARI4D-ProtoB (Semi-Oracle)} & \textit{53.0} & \textit{49.2} & \textit{106.15} & \textit{138.26} & \textit{50.4} & \textit{0.794} & \textit{1059.3} & \textit{10.3} \\
      & \textit{CARI4D-ProtoA (Full-Oracle)} & \textit{41.4} & \textit{48.1} & \textit{16.94} & \textit{26.70} & \textit{0.0} & \textit{0.879} & \textit{105.4} & \textit{14.1} \\
    \bottomrule
  \end{tabular}}
  \vspace{2pt}
  \parbox{\textwidth}{\footnotesize$^*$On \texttt{toolbox}, CARI4D-Wild loses tracking completely (Contact~F1 $= 0.000$, HoldGap $= 1{,}731\,\text{mm}$), trivially yielding $0.0\,\text{mm}$ penetration.}
\end{table}

\section{Retargeting Mechanics, Geometry Audits, and Full 52-Clip Benchmark}
\label{app:retarget}

\subsection{Detailed Solver Formulations and Refinement Layers}

\paragraph{Hand Continuation and Keyframe Dynamic Programming.}
In Equation~\eqref{eq:hand_opt}, witness anchors are scaled outward by $1.18\times$ and re-projected onto the object mesh, while collision continuation progresses across $\kappa \in \{1, 3.5, 10, 32\}$. Multi-seed optimization runs on sparsely sampled keyframes ($\approx 16\%$ of frames), keeping up to $4$ local minima per keyframe linked globally via dynamic programming over per-keyframe costs plus velocity-bounded transition energy, with coupled 32-DoF bimanual re-solves whenever hands come within $10\,\text{cm}$.

\paragraph{Elastic Conic Body SQP and Control-Rate Lifting.}
At source video rate ($\approx 30\,\text{Hz}$), a four-mode foot-contact Viterbi pass segments stance anchors $a_k \in SE(2)$ and each SQP iteration solves a sparse elastic conic QP via Clarabel (QDLDL factorization):
\begin{equation}
  \min_{\delta,\, s \ge 0}\;\; \frac{1}{2}\big\lVert J\delta - r \big\rVert^2 + \frac{1}{2}\delta^\top D\delta + \rho\,\mathbf{1}^\top s \quad \text{s.t.}\quad l - s \le C\delta \le u + s,\quad h_l \le H\delta \le h_u,
  \label{eq:app_sqp}
\end{equation}
globalized by forward-kinematics-only backtracking on the exact $\ell_1$ merit function $\Phi = \tfrac{1}{2}\lVert r \rVert^2 + \rho \lVert v \rVert_1$. Lifting to $50\,\text{Hz}$ applies monotone cubic / rotation-spline upsampling, a linear-time pentadiagonal acceleration smoother $\hat{y} = (I + \lambda D_2^\top D_2)^{-1} y$ ($\lambda = 1.5$ root, $1.8$ joints), stance-leg snapping, and per-frame palm-anchored Gauss--Newton alignment tracking a virtual palm anchor $11.5\,\text{cm}$ ahead of wrist-yaw with Huber-like saturation $\operatorname{sat}_\delta(d) = (1 + \lVert d \rVert^2/\delta^2)^{-1/4} d$.

\paragraph{Finger-Corridor QP, Guarded Relaxation, and Dual-Backend Audit.}
Residual finger--scene or inter-hand intrusions are repaired inside a temporal Clarabel QP corridor ($\tfrac{1}{2}\delta^\top(I + 1.5 D_1^\top D_1 + 18 D_2^\top D_2)\delta$), polished by $10$ sweeps of guarded red--black manifold relaxation:
\begin{equation}
  q_t \leftarrow q_t \oplus \tau \cdot \frac{1}{2}\Big[(q_{t-1} \ominus q_t) + (q_{t+1} \ominus q_t)\Big], \qquad \tau \in \{0.45, 0.24, 0.10\},
  \label{eq:app_redblack}
\end{equation}
accepting local updates only if foot error ($\le 0.42\,\text{mm}$), palm tracking error ($\le 3.2\,\text{mm}$), and collision depths ($\le 1.80\,\text{mm}$) remain inside the local caps. The export audit uses convex GJK/EPA and narrow-phase \texttt{libccd}. Its nominal penetration limits are $2.0\,\text{mm}$ for the environment, $0.0\,\text{mm}$ for lower-body--object contact, $3.0\,\text{mm}$ for self-collision, $2.0\,\text{mm}$ for the floor, and $6.0\,\text{mm}$ for GJK/EPA hand--object contact. Other targets are a nonnegative ZMP margin, grounded slip $\le 1.0\,\text{cm/s}$, foot tilt P95 $\le 1.0^\circ$, pelvis roll $\le 18^\circ$, mimic residual $<10^{-10}\,\text{rad}$, and a two-step GPU preflight.

\paragraph{Exceptions in the benchmark.}
The $52$-clip benchmark includes trajectories outside these targets. In particular, Task~2 has $4.14\,\text{mm}$ lower-body--object penetration, $2.41\,\text{mm}$ floor penetration, $4.76\,\text{mm}$ self-penetration, $6.78\,\text{mm}$ hand penetration by GJK/EPA, and $1.25\%$ ZMP violations. Aggregate measurements alone cannot establish which clips passed every export check.

\subsection{Complete 13-Column 52-Clip Six-Task Retargeting Benchmark}

Table~\ref{tab:app_retarget_full} provides kinematic and physical fidelity measurements across both the $20$ core clips (Tasks~1--3) and all $32$ evaluated Tasks~4--6 clips ($10$ chair tucking, $7$ articulated hinged closet door, $15$ chair-top bottle), together with per-task baseline comparisons and the pooled $52$-clip aggregate. On the 12-clip speed-up audit (Tasks~1--2), eliminating the second control-rate coupled SQP cuts parallel wall time from $5{,}855\,\text{s}$ ($97.6\,\text{min}$) to $424\,\text{s}$ ($7.06\,\text{min}$, $13.8\times$ faster; $4.4\times$--$16.5\times$ per clip) while tightening mop-shaft enveloping palm clearances from $[35.0, 27.0]\,\text{mm}$ to $[8.1, 0.6]\,\text{mm}$ (\texttt{t3\_02}) and $[3.2, -0.1]\,\text{mm}$ (\texttt{t3\_05}).

\begin{table}[H]
  \caption{\textbf{Retargeting results on 52 clips.} Penetration depths and ZMP margins are in mm. Hand--object penetration uses MuJoCo \texttt{libccd} except for entries marked $^\dagger$ (GJK/EPA). Table~\ref{tab:app_hand_contacts} compares both collision checkers.}
  \label{tab:app_retarget_full}
  \centering
  \renewcommand{\arraystretch}{1.18}
  \setlength{\tabcolsep}{3pt}
  \resizebox{\textwidth}{!}{%
  \begin{tabular}{@{}lcccccccccccc@{}}
    \toprule
    \textbf{Method} & $n$ & Env. & Floor & Self & LB--Obj. & Hand--Obj. & ZMP med. & Viol. (\%) & Slip & Tilt ($^\circ$) & Roll ($^\circ$) & Leg jerk \\ 
    \midrule
    \multicolumn{13}{@{}l}{\textit{Tasks 1--3 Core ($20$ clips: $6$ carton, $6$ mop, $8$ blind case)}} \\
    HOI-Retarget & 20 & 197.74 & 42.26 & 114.51 & 35.52 & 91.74 & $-$130.04 & 80.15 & 11.42 & 33.59 & 18.05 & 105.7 \\
    EMR (own / fixed) & 20 & 123.51 & 3.50 & 7.94 & 6.43 / 17.09 & 90.71 / 123.54 & $-$81.19 & 70.57 & 13.07 & 9.06 & 12.88 & 162.8 \\
    Ours (base) & 20 & \textbf{0.00} & \textbf{0.38} & \textbf{1.19} & \textbf{0.00} & 14.11 & $+$34.20 & 27.08 & 0.51 & 0.11 & 21.86 & 411.9 \\
    \textbf{Ours (refined)} & 20 & \textbf{0.00} & 1.05 & 2.10 & 1.24 & \textbf{3.99}$^\dagger$ & \textbf{$+$39.82} & \textbf{0.38} & \textbf{0.17} & \textbf{0.06} & \textbf{6.13} & 149.6 \\
    Ours, T1 carton & 6 & 0.00 & 0.47 & 1.05 & 0.00 & 3.03$^\dagger$ & $+$40.0 & 0.0 & 0.12 & 0.05 & 5.9 & 153 \\
    Ours, T2 mop & 6 & 0.00 & 2.41 & 4.76 & 4.14 & 6.78$^\dagger$ & 34.7 & 1.25 & 0.30 & 0.11 & 8.6 & 149 \\
    Ours, T3 case & 8 & 0.00 & 0.45 & 0.91 & 0.00 & 2.60$^\dagger$ & 43.6 & 0.0 & 0.10 & 0.03 & 4.5 & 148 \\
    \midrule
    \multicolumn{13}{@{}l}{\textit{Tasks 4--6 ($32$ clips: per-task breakdown and pooled mean)}} \\
    \addlinespace[3pt]
    T4 chair, HOI-R & 10 & 50.5 & 39.5 & 99.6 & 154.4 & 13.7 & $-$80 & 73.7 & 8.38 & 30.5 & 14.4 & 82 \\
    T4 chair, EMR (fixed) & 10 & 3.0 & 3.1 & 6.3 & 3.6 & 41.9 & $-$199 & 73.3 & 10.27 & 3.4 & 9.2 & 130 \\
    T4 chair, \textbf{Ours} & 10 & \textbf{0.00} & \textbf{0.72} & \textbf{0.90} & \textbf{0.00} & \textbf{5.23}$^*$ & \textbf{$+$45.5} & \textbf{0.0} & \textbf{0.49} & \textbf{0.20} & \textbf{3.81} & 156 \\
    \addlinespace[3pt]
    T5 door, HOI-R & 7 & 21.6 & 44.9 & 116.3 & 58.0 & 191.3 & $-$35 & 59.7 & 8.63 & 28.7 & 16.8 & 73 \\
    T5 door, EMR (fixed) & 7 & 0.0 & 2.6 & 15.0 & 0.0 & 214.9 & $+$54 & 34.8 & 6.36 & 2.7 & 4.9 & 172 \\
    T5 door, \textbf{Ours} & 7 & \textbf{0.00} & \textbf{0.70} & \textbf{0.88} & \textbf{0.00} & \textbf{7.88}$^*$ & \textbf{$+$70.6} & \textbf{0.0} & \textbf{0.42} & \textbf{0.20} & \textbf{4.06} & 147 \\
    \addlinespace[3pt]
    T6 bottle, HOI-R & 15 & 118.1 & 32.0 & 82.6 & 4.3 & 0.0$^\ddagger$ & $-$80 & 75.2 & 7.17 & 34.7 & 10.8 & 74 \\
    T6 bottle, EMR (fixed) & 15 & 43.0 & 3.1 & 6.0 & 0.0 & 8.9$^\ddagger$ & $-$14 & 56.2 & 5.04 & 7.1 & 7.8 & 83 \\
    T6 bottle, \textbf{Ours} & 15 & \textbf{0.00} & \textbf{0.76} & \textbf{0.75} & \textbf{0.00} & \textbf{1.74}$^*$ & \textbf{$+$43.8} & \textbf{0.0} & \textbf{0.08} & \textbf{0.02} & \textbf{3.52} & 154 \\
    \addlinespace[3pt]
    T4--6 pooled, HOI-R & \textbf{32} & 75.85 & 37.2 & 95.3 & 62.94 & 46.12 & $-$70.4 & 71.4 & 7.87 & 32.1 & 13.22 & 76 \\
    T4--6 pooled, EMR (own / fixed) & \textbf{32} & 21.10 & 3.0 & 8.1 & 1.35 / 1.13 & 64.74 / 64.27 & $-$56.9 & 56.9 & 6.96 & 5.0 & 7.59 & 117 \\
    T4--6 pooled, \textbf{Ours} & \textbf{32} & \textbf{0.00} & \textbf{0.73} & \textbf{0.82} & \textbf{0.00} & \textbf{1.87}$^\dagger$ & \textbf{$+$50.2} & \textbf{0.0} & \textbf{0.28} & \textbf{0.12} & \textbf{3.73} & 153 \\
    \midrule
    \multicolumn{13}{@{}l}{\textit{All Six Tasks Pooled ($52$ real-world clips)}} \\
    HOI-Retarget & 52 & 122.73 & 39.12 & 102.66 & 52.39 & 63.67 & $-$93.34 & 74.73 & 9.23 & 32.66 & 15.08 & 87.6 \\
    EMR (own / fixed) & 52 & 60.49 & 3.17 & 8.01 & 3.31 / 7.27 & 74.73 / 87.07 & $-$66.24 & 62.12 & 9.31 & 6.55 & 9.62 & 134.7 \\
    \textbf{Ours (refined)} & \textbf{52} & \textbf{0.00} & \textbf{0.85} & \textbf{1.31} & \textbf{0.48} & \textbf{2.69}$^\dagger$ & \textbf{$+$46.21} & \textbf{0.15} & \textbf{0.24} & \textbf{0.10} & \textbf{4.65} & 151.8 \\
    \bottomrule
  \end{tabular}}
  \vspace{2pt}
  \parbox{\textwidth}{\footnotesize LB denotes lower body. Slip is in cm/s. Tilt and roll are in degrees. Paired EMR entries use its own and the fixed object pose. $^*$These entries use \texttt{libccd}. Median EMR object shifts are $17.0$ and $13.9\,\text{mm}$ on Tasks~1--3 and 4--6, respectively. $^\ddagger$For the bottle, HOI-Retarget and fixed-object EMR have hand gaps of $21.34$ and $36.58\,\text{mm}$, respectively. Low penetration alone does not imply good contact.}
\end{table}

\begin{table}[H]
  \caption{\textbf{Hand contact measurements by evaluation set (mm).} Paired EMR values use its own object path and the fixed scene path, respectively.}
  \label{tab:app_hand_contacts}
  \centering
  \small
  \renewcommand{\arraystretch}{1.12}
  \setlength{\tabcolsep}{3pt}
  \begin{tabular*}{\textwidth}{@{\extracolsep{\fill}}lrrrrrrr@{}}
    \toprule
    & \multicolumn{3}{c}{Hand gap} & \multicolumn{3}{c}{Hand penetration (\texttt{libccd})} & \multicolumn{1}{c}{GJK/EPA} \\
    \cmidrule(lr){2-4}\cmidrule(lr){5-7}\cmidrule(l){8-8}
    \textbf{Clips} & HOI-Retarget & EMR & Ours & HOI-Retarget & EMR & Ours & Ours \\
    \midrule
    Tasks 1--3 (20) & 0.00 & 3.63 / 3.99 & 0.00 & 91.74 & 90.71 / 123.54 & 16.88 & 3.99 \\
    Tasks 4--6 (32) & 10.00 & 0.05 / 17.16 & 0.00 & 46.12 & 64.74 / 64.27 & 4.17 & 1.87 \\
    All tasks (52) & 6.16 & 1.43 / 12.10 & 0.00 & 63.67 & 74.73 / 87.07 & 9.06 & 2.69 \\
    \bottomrule
  \end{tabular*}
\end{table}

\clearpage
\section{Dynamics Hyperparameters, Full Ablations, and World-Model Accuracy}
\label{app:dynamics}

\subsection{Simulation Settings, World-Model Training, and Multi-GPU Synchronization}

Each of the $4{,}096$ training worlds ($4 \times 1{,}024$ on $4\times$ RTX~4090 GPUs; $55$--$61\,\text{k}$ env steps/s/suite) independently draws a 67-D privileged context $\xi$: torso CoM offset $\pm [2.5, 3.0, 3.0]\,\text{cm}$, joint encoder bias $\pm 0.01\,\text{rad}$ across all $63$ joints, and object mass/inertia scale $\in [0.9, 1.1]$. The neural dynamics network $f_\theta$ is a 3-hidden-layer MLP ($2{,}048$ units, LayerNorm, GELU) trained on 8-step transition windows (batch $2{,}048$, $10$ batches/update, Muon + Adam) minimizing Bryson-normalized state MSE plus contact BCE:
\begin{equation}
  \mathcal{L}(\theta) = \frac{\sum_{g} d_g\, \sigma_g^{-2}\, \mathrm{MSE}_g}{\sum_g d_g} + \lambda_c\,\operatorname{BCE}\!\big(\hat{\ell},\, \mathbf{1}[\ell > 0]\big), \qquad \lambda_c = 1.0.
  \label{eq:app_wm_loss}
\end{equation}
Action targets pass into $f_\theta$ through a softplus-smoothed clamp ($0.005\,\text{rad}$ margin, matching hard clips within $3.5 \times 10^{-3}\,\text{rad}$ while keeping non-zero gradients). Imagination rolls out for $H = 32$ steps ($0.64\,\text{s}$, $\gamma = 0.99$) with Polyak actor EMA ($\beta = 0.997$) and stratified reset mixing ($\alpha_{\text{start}}=0.06$, $\alpha_{\text{unif}}=0.44$, $\alpha_{\text{hard}}=0.50$, $\eta = 25$). Model and actor--critic updates are captured as static CUDA graphs over local per-GPU replay buffers ($1{,}200$ steps/world) paired with out-of-graph flat-vector all-reduce parameter averaging every $10$ environment steps. Optional per-clip grip offset tables $g_t$ are accepted strictly via 64-world zero-policy non-regression gating on \texttt{S1}. Object mass priors are $0.85\,\text{kg}$ (Task~1 carton, hand $\mu=0.80$), $0.65\,\text{kg}$ (Task~2 mop, 55/25/20\% split, $\mu=0.85$), $0.60$--$0.80\,\text{kg}$ (Task~3 case, $\mu=0.75$--$0.80$), $3.2\,\text{kg}$ (Task~4 chair, $\mu=0.28$), $3.0\,\text{kg}$ (Task~5 $1$-DoF hinged closet door, $\mu=0.35$), and $0.15\,\text{kg}$ (Task~6 bottle, $\mu=0.45$).

\subsection{Controlled Comparisons and Diagnostics}

We evaluate the controllers in Table~\ref{tab:app_stab} on the same 12 references from Tasks~1--2. Each reference contributes 64 trials per seed. The separate stance comparison in Table~\ref{tab:app_gait} uses four standing case-carrying clips. Table~\ref{tab:app_factorial} lists the evaluation set for each additional diagnostic.

\begin{table}[H]
  \caption{\textbf{Tracking on fixed references.} Entries give SR in percent (successes) followed by mean completion fraction in percent.}
  \label{tab:app_stab}
  \centering
  \setlength{\tabcolsep}{4.1pt}
  \renewcommand{\arraystretch}{1.15}
  \resizebox{\textwidth}{!}{%
  \begin{tabular}{@{}lccccc@{}}
    \toprule
    \textbf{Learner configuration} & \makecell{\textbf{Task 1}\\S2, 384 trials} & \makecell{\textbf{Task 2}\\S2, 384 trials} & \makecell{\textbf{All 12 clips}\\S2, 768 trials} & \makecell{\textbf{All 12 clips}\\S3, 768 trials} & \makecell{\textbf{SR $\ge 50\%$}\\S2, clips} \\
    \midrule
    Zero-Residual PD Replay & 0.0 (0) / 19.5 & 0.0 (0) / 12.8 & \textbf{0.0 (0)} / 16.1 & --- & 0 / 12 \\
    Baseline World-Model Learner (Phase 1) & 13.8 (53) / 46.2 & 65.6 (252) / 77.7 & \textbf{39.7 (305)} / 61.9 & --- & 5 / 12 \\
    Baseline World-Model Learner (Phase 2 Polish) & 34.9 (134) / 59.0 & 53.6 (206) / 67.4 & \textbf{44.3 (340)} / 63.2 & --- & 5 / 12 \\
    Stabilized Learner (Phase 1, Polyak EMA) & 46.1 (177) / 65.9 & 78.4 (301) / 85.0 & \textbf{62.2 (478)} / 75.4 & --- & \textbf{9 / 12} \\
    \textbf{Stabilized Learner (Phase 2 Polish, EMA)} & \textbf{51.0 (196)} / 67.5 & \textbf{80.7 (310)} / 86.4 & \textbf{65.9 (506)} / 76.9 & \textbf{67.2 (516)} / 78.2 & \textbf{9 / 12} \\
    \bottomrule
  \end{tabular}}
\end{table}

\begin{table}[H]
  \caption{\textbf{Paired before-vs-after gait quality on standing Task~3a clips (\texttt{c1\_01, 03, 05, 07}).} Arrows show unstabilized $\to$ stance-stabilized rollouts; suite \texttt{S2/S3} \texttt{SR} rises simultaneously from $43.0\% / 43.8\%$ to $56.6\% / 61.7\%$.}
  \label{tab:app_gait}
  \centering
  \setlength{\tabcolsep}{5pt}
  \renewcommand{\arraystretch}{1.13}
  \resizebox{\textwidth}{!}{%
  \begin{tabular}{@{}lcccccc@{}}
    \toprule
    \textbf{Episode} & \textbf{Slip / Stance (cm)} $\downarrow$ & \textbf{Slip Speed (cm/s)} $\downarrow$ & \textbf{Foot Tilt P95 ($^\circ$)} $\downarrow$ & \textbf{Leg Accel RMS} $\downarrow$ & \textbf{Leg Jerk RMS} $\downarrow$ & \textbf{Obj.\ Err.\ (cm)} \\
    \midrule
    \texttt{c1\_01} & 12.7 $\to$ \textbf{5.9} & 18.0 $\to$ \textbf{8.4} ($-53.3\%$) & 8.8 $\to$ \textbf{7.0} & 69 $\to$ \textbf{35} & 5,272 $\to$ \textbf{2,464} & 8.2 $\to$ 9.3 \\
    \texttt{c1\_03} & 12.3 $\to$ \textbf{8.0} & 18.6 $\to$ \textbf{12.1} ($-34.9\%$) & 12.6 $\to$ \textbf{6.9} & 53 $\to$ \textbf{41} & 3,806 $\to$ \textbf{2,784} & 2.4 $\to$ 5.1 \\
    \texttt{c1\_05} & 16.1 $\to$ \textbf{10.5} & 21.9 $\to$ \textbf{14.3} ($-34.7\%$) & 12.6 $\to$ \textbf{8.0} & 49 $\to$ \textbf{42} & 3,504 $\to$ \textbf{2,851} & 2.6 $\to$ 3.2 \\
    \texttt{c1\_07} & 15.2 $\to$ \textbf{6.6} & 15.4 $\to$ \textbf{6.7} ($-56.5\%$) & 7.9 $\to$ \textbf{4.6} & 30 $\to$ \textbf{26} & 2,041 $\to$ \textbf{1,732} & 4.3 $\to$ \textbf{3.5} \\
    \midrule
    \textbf{Median Rel.\ $\Delta$} & \textbf{$-$45.2\%} (4/4 $\downarrow$) & \textbf{$-$44.0\%} (4/4 $\downarrow$) & \textbf{$-$39.2\%} (4/4 $\downarrow$) & \textbf{$-$18.5\%} (4/4 $\downarrow$) & \textbf{$-$22.7\%} (4/4 $\downarrow$) & --- \\
    \bottomrule
  \end{tabular}}
\end{table}

\clearpage
\begin{table}[H]
  \caption{\textbf{System comparisons, ablations, and diagnostic studies.} Each row lists its own evaluation set.}
  \label{tab:app_factorial}
  \centering
  \renewcommand{\arraystretch}{1.12}
  \footnotesize
  \setlength{\tabcolsep}{5pt}
  \begin{tabular}{@{} >{\raggedright\arraybackslash}p{4.3cm} >{\raggedright\arraybackslash}p{8.2cm} >{\raggedright\arraybackslash}p{3.8cm} @{}}
    \toprule
    \textbf{Pipeline Component / Study} & \textbf{Verified Experimental Finding} & \textbf{Evaluation Scope} \\
    \midrule
    Full reconstruction pipeline (Section~\ref{sec:metahuman}) & Object Chamfer PA and hold gap are $92.0\%$ and $99.0\%$ lower than CARI4D-Wild. This comparison does not isolate the visual critic. & 18 InterCap clips \\
    Cavity-Preserving CoACD (Section~\ref{sec:metahuman}) & Prevents coarse convex hulls from sealing the Task~3 handle loop ($>35\%$ air occlusion $\to$ $8$--$11$ clear hulls). & Task~3 blind rooms \\
    Polyak Actor EMA (Section~\ref{sec:dynamics}) & Outperforms best live snapshot on \texttt{S1} in $4/4$ runs by $+8.3$ to $+23.4\,\text{pp}$ ($4/4$ selected). & 4 room suites \\
    Per-Clip Stratified Resets (Eq.~\ref{eq:strat_reset}) & Cuts top-1 reset-bin probability from median $20.4\%$ (max $30.5\%$) to $3.3$--$4.4\%$ (swings $\pm 45 \to \le 8$ w). & Tasks~1--2 suites \\
    $SE(2)$ State Invariance (Section~\ref{sec:dynamics}) & The room-frame variant lasted $55$--$67$ steps in the early audit. & Early dynamics audit \\
    Differentiable Stance Cost $\ell_t^{\text{stance}}$ & Paired standing audit: $-44.0\%$ slip, $-39.2\%$ foot tilt, $-22.7\%$ leg jerk, $+13.6/+17.9\,\text{pp}$ \texttt{SR} (Table~\ref{tab:app_gait}). & Task~3a ($4$ clips) \\
    Reference-Version Coupling & Swapping regenerated references under fixed policies drops strict coverage $14/15 \to 0/15$ ($9.45\,\text{cm} / 10.66^\circ$ shift). & 15 matched clips \\
    Training Set Size & With a fixed budget, the strict count rises from $15/21$ to $20/62$ and the force-verified count from $12/21$ to $15/62$. & $21$ vs.\ $62$ training clips \\
    Static Scene Proximity (WM opt-in) & 8-step open-loop object err.\ $1.87$ vs.\ $1.74\,\text{mm}$; closed-loop prefix $0.476$ vs.\ $0.479$ (kept off by default). & 20 bottle clips ($243\text{k}$ win) \\
    Object-Rel.\ Wrist Feedback (opt-in) & \texttt{SR} $52.0 \to 52.5\%$, action qual.\ $10.9 \to 12.3\%$, wrist med.\ $29.5 \to 28.5\,\text{mm}$, \texttt{Stable} $32.0 \to 31.0\%$. & 84 eps ($10{,}752$ w) \\
    Bottle Reset Probe & The naive probe missed a $19.02\,\text{N}$ press ($0/2{,}432$). Revised geometry and references yield $1{,}379/1{,}920$ on a different set. & Task~6 (19 vs.\ 15 clips) \\
    \bottomrule
  \end{tabular}
\end{table}

\subsection{World-Model Open-Loop Prediction Errors (Tasks 1--2)}

\begin{table}[H]
  \caption{\textbf{World-model open-loop errors ($k \in \{1, 4, 8\}$ steps $= 20, 80, 160\,\text{ms}$) and pre-failure tracking metrics on \texttt{S2} (12 frozen clips).}}
  \label{tab:app_wm}
  \centering
  \setlength{\tabcolsep}{5.1pt}
  \renewcommand{\arraystretch}{1.13}
  \resizebox{\textwidth}{!}{%
  \begin{tabular}{@{}lccccccc@{}}
    \toprule
    \textbf{Episode} & \makecell{\textbf{WM object (cm)}\\$k=1/4/8$} & \makecell{\textbf{WM root}\\$k=8$ (cm)} & \makecell{\textbf{Contact}\\Acc./Rec., $k=8$} & \makecell{\textbf{Object pos. (cm)}\\Mean / P95} & \makecell{\textbf{Object rot.}\\($^\circ$)} & \makecell{\textbf{Body error}\\(cm)} & \makecell{\textbf{Mimic P95}\\(rad)} \\
    \midrule
    \texttt{t2\_01} & 0.18 / 1.06 / 2.19 & 2.47 & 0.949 / 0.885 & 5.46 / 11.91 & 9.3 & 4.48 & 0.314 \\
    \texttt{t2\_02} & 0.65 / 4.89 / 11.43 & 8.64 & 0.951 / 0.577 & 10.65 / 23.05 & 19.2 & 5.60 & 0.399 \\
    \texttt{t2\_03} & 0.60 / 4.30 / 9.46 & 5.19 & 0.974 / 0.839 & 9.07 / 16.90 & 10.4 & 4.29 & 0.396 \\
    \texttt{t2\_04} & 0.42 / 2.46 / 5.85 & 5.15 & 0.970 / 0.646 & 10.17 / 21.43 & 20.3 & 5.86 & 0.334 \\
    \texttt{t2\_05} & 0.08 / 0.53 / 1.29 & 2.43 & 0.982 / 0.956 & 7.08 / 12.43 & 11.7 & 4.73 & 0.218 \\
    \texttt{t2\_06} & 0.20 / 1.24 / 2.73 & 2.55 & 0.958 / 0.925 & 4.73 / 10.25 & 8.3 & 5.67 & 0.256 \\
    \texttt{t3\_01} & 0.13 / 0.95 / 2.21 & 2.14 & 0.952 / 0.951 & 6.29 / 11.45 & 6.2 & 5.21 & 0.278 \\
    \texttt{t3\_02} & 0.14 / 0.98 / 2.22 & 2.37 & 0.940 / 0.950 & 5.51 / 11.89 & 5.6 & 3.67 & 0.269 \\
    \texttt{t3\_03} & 0.33 / 2.87 / 7.49 & 4.35 & 0.941 / 0.936 & 5.96 / 13.18 & 5.9 & 3.43 & 0.264 \\
    \texttt{t3\_04} & 0.34 / 3.09 / 8.62 & 4.78 & 0.929 / 0.857 & 7.41 / 17.70 & 12.4 & 4.19 & 0.290 \\
    \texttt{t3\_05} & 0.20 / 1.64 / 4.05 & 3.04 & 0.915 / 0.904 & 6.01 / 12.46 & 7.2 & 3.45 & 0.278 \\
    \texttt{t3\_06} & 0.18 / 1.27 / 3.04 & 3.18 & 0.924 / 0.903 & 4.76 / 11.29 & 6.3 & 3.42 & 0.246 \\
    \bottomrule
  \end{tabular}}
\end{table}

\clearpage
\subsection{One Policy per Room on the 20-Clip Benchmark}
\label{app:room_benchmark}

We train one policy per room on a set of $20$ clips from Tasks~1--3. Training takes $68$--$70$ minutes per room on four RTX~4090 GPUs. Task~3 uses separate rooms for Tracks A and B. Track A starts at frame zero and Track B uses the audited reset frame. Table~\ref{tab:app_room_benchmark} reports this benchmark separately from the six-task evaluation in Table~\ref{tab:master_dynamics}. Each row pools $128$ randomized trials per clip across \texttt{S2} and \texttt{S3}.

\begin{table}[H]
  \caption{\textbf{Reference tracking with one policy per room on Tasks~1--3.} Duration is the total reference length in seconds. The success criteria are defined in Section~\ref{sec:exp_setup}. Grasp is the grasp match rate. Slip is measured in cm/s.}
  \label{tab:app_room_benchmark}
  \centering
  \footnotesize
  \renewcommand{\arraystretch}{1.22}
  \setlength{\tabcolsep}{2.5pt}
  \begin{tabular*}{\textwidth}{@{\extracolsep{\fill}}lrrrrrrrr@{}}
    \toprule
    \textbf{Task and room} & \textbf{Clips} & \textbf{Duration} & \textbf{Successes / trials} & \textbf{SR (\%)} & \textbf{Safe SR (\%)} & \textbf{Stable SR (\%)} & \textbf{Grasp (\%)} & \textbf{Slip} \\
    \midrule
    Task 1 $\cdot$ Carton & 6 & 27.6 & 454/768 & 59.1 & 57.0 & 17.4 & 92.3 & 12.5 \\
    Task 2 $\cdot$ Mop & 6 & 43.8 & 680/768 & 88.5 & 86.3 & 27.7 & 98.4 & 10.7 \\
    Task 3a $\cdot$ Case A & 4 & 12.6 & 335/512 & 65.4 & 65.0 & 33.8 & 99.6 & 11.5 \\
    Task 3b $\cdot$ Case B & 4 & 14.1 & 385/512 & 75.2 & 74.6 & 39.8 & 98.8 & 7.5 \\
    \midrule
    \textbf{Pooled} & \textbf{20} & \textbf{98.0} & \textbf{1,854/2,560} & \textbf{72.4} & \textbf{70.9} & \textbf{28.3} & \textbf{97.2} & \textbf{10.6} \\
    \bottomrule
  \end{tabular*}
\end{table}

\paragraph{Repeatability.}
Repeating the evaluation with frozen inputs gives $1{,}849$ tracking successes versus $1{,}854$ originally and $743$ strict successes versus $724$. The separate PD replay control covers $12$ references ($71.4\,\text{s}$) from Tasks~1--2 on \texttt{S2} only (Table~\ref{tab:app_stab}).

\subsection{Six-Task Trial Counts and Contact Diagnostics}
\label{app:six_counts}

\begin{table}[H]
  \caption{\textbf{Trial counts for Table~\ref{tab:master_dynamics}.} Each reference contributes $128$ trials. CF is the mean completion fraction.}
  \label{tab:app_trial_counts}
  \centering
  \small
  \renewcommand{\arraystretch}{1.24}
  \setlength{\tabcolsep}{4pt}
  \begin{tabular*}{\textwidth}{@{\extracolsep{\fill}}lrrr@{}}
    \toprule
    \textbf{Task} & \textbf{Successes / trials} & \textbf{CF (\%)} & \textbf{References with SR $\geq 50\%$} \\
    \midrule
    Task 1 $\cdot$ Carton carry & 1,631/2,176 & 87.7 & 12/17 \\
    Task 2 $\cdot$ Floor mopping & 1,836/2,048 & 93.5 & 16/16 \\
    Task 3 $\cdot$ Case carry & 1,850/2,560 & 89.6 & 19/20 \\
    Task 4 $\cdot$ Chair tucking & 1,273/1,280 & 99.9 & 10/10 \\
    Task 5 $\cdot$ Door opening & 376/896 & 77.0 & 3/7 \\
    Task 6 $\cdot$ Bottle pickup & 1,379/1,920 & 93.2 & 13/15 \\
    \midrule
    \textbf{Pooled} & \textbf{8,345/10,880} & \textbf{90.8} & \textbf{73/85} \\
    \bottomrule
  \end{tabular*}
\end{table}

The two case-carrying rooms contribute to one task in Table~\ref{tab:app_trial_counts}. The last column counts references for which at least 64 of the 128 trials succeeded. The \texttt{object\_writes\_after\_reset} counter was zero for all $10{,}880$ trials.

For Tasks~4--6 in Table~\ref{tab:master_dynamics}, we train from scratch in the locked rooms. Grasp match rates are $95.0\%$, $71.9\%$, and $94.5\%$ for the chair, door, and bottle, respectively. Slip speeds are $6.7$, $8.3$, and $7.9\,\text{cm/s}$ in the same order.

\clearpage
\subsection{Six-Task Closed-Loop Continuous Trajectory Gallery}
\label{app:trajectories}

\begin{figure}[H]
  \centering
  \vspace{-4pt}
  \includegraphics[width=0.90\textwidth]{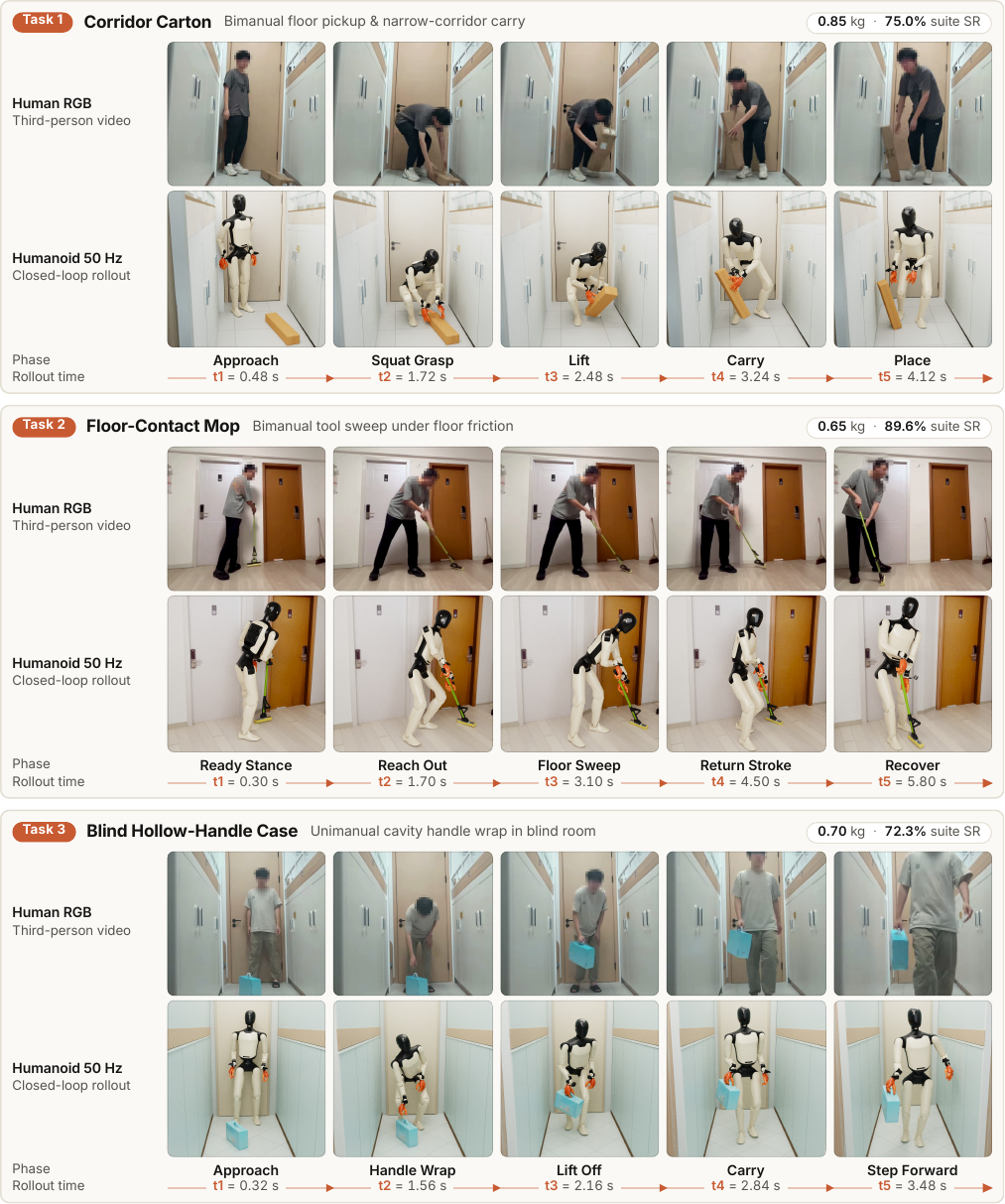}
  \vspace{-4pt}
  \caption{\textbf{Selected frames from closed-loop trajectories for Tasks 1--3.} Synchronized third-person human video (top rows, face-anonymized) and $50\,\text{Hz}$ MuJoCo closed-loop humanoid rollouts (bottom rows, strictly zero mid-episode object writes) across corridor carton relocation (Task~1), floor-contact sponge mopping (Task~2), and blind hollow-handle case carrying (Task~3).}
  \label{fig:app_traj_1}
\end{figure}

\begin{figure}[H]
  \centering
  \includegraphics[width=0.90\textwidth]{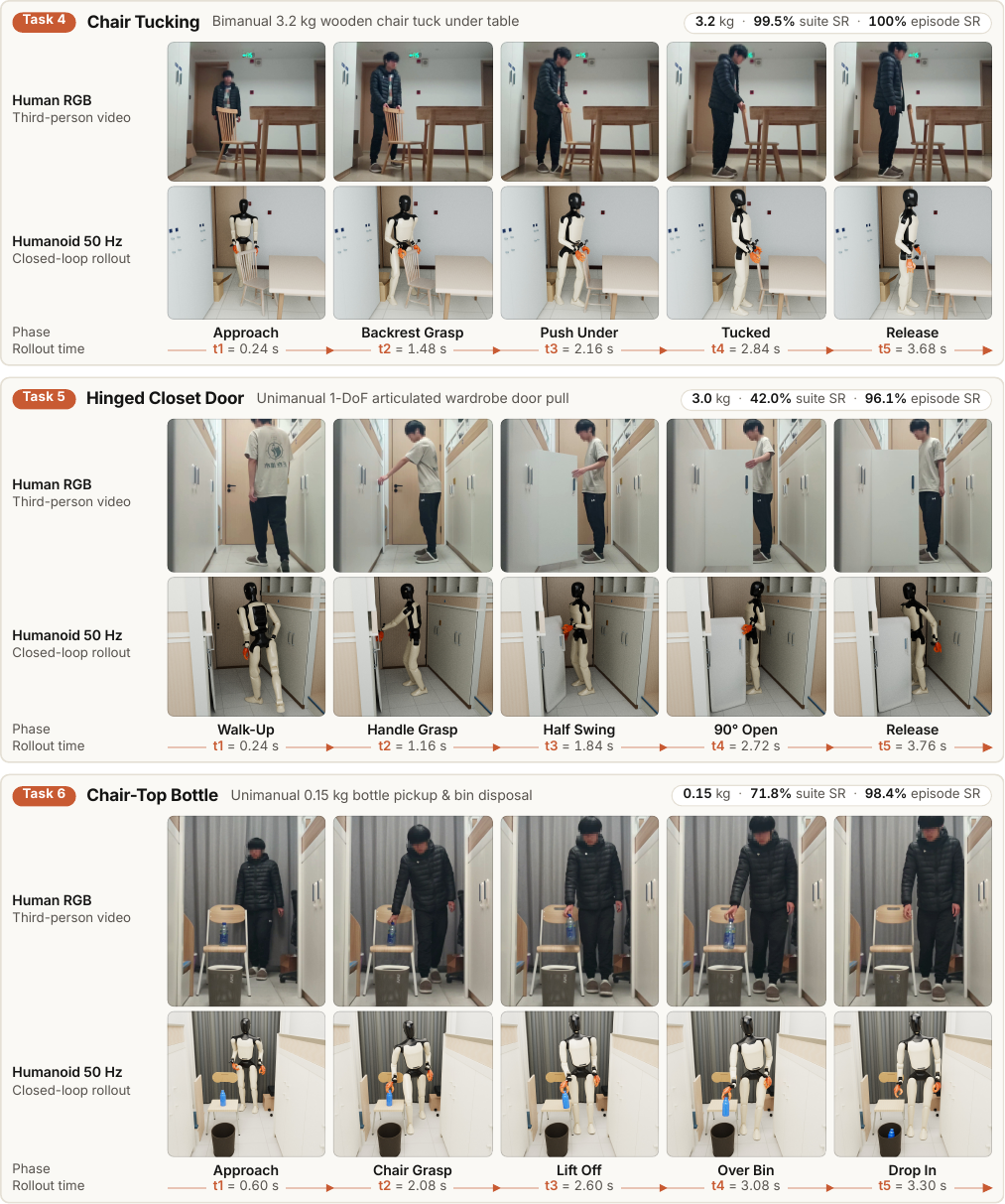}
  \vspace{-2pt}
  \caption{\textbf{Selected frames from closed-loop trajectories for Tasks 4--6.} Synchronized third-person human video (top rows, face-anonymized) and $50\,\text{Hz}$ MuJoCo closed-loop humanoid rollouts (bottom rows, strictly zero mid-episode object writes) across bimanual chair tucking (Task~4), $1$-DoF articulated hinged closet-door opening (Task~5), and chair-top lightweight bottle pickup and disposal (Task~6).}
  \label{fig:app_traj_2}
\end{figure}

Figures~\ref{fig:app_traj_1} and~\ref{fig:app_traj_2} show five sampled frames from each example. The suite SR aggregates a task's evaluated episodes. The episode SR, when shown, refers only to the illustrated reference. Phase labels describe the intended motion.

\clearpage

\clearpage
\section{Limitations}
\label{app:limitations}

\paragraph{Version and release plan.}
All results in this report come from the original implementation of \textit{Human, Meta-Human, Humanoid}. We completed all experiments and evaluations before the public release of GPT-6.3 Astra. To take full advantage of the new model's capabilities, we are redesigning how agents reconstruct, inspect, and revise each demonstration. In the original workflow, repeated model calls at these stages (Appendix~\ref{app:tokens}) made large-scale data generation costly and time-consuming. The redesign could substantially increase the number of demonstrations we can generate within a fixed time and compute budget. We will evaluate the rebuilt pipeline separately and plan to open-source it once the refactor is complete.

\paragraph{What a successful rollout means.}
Each controller follows a specified reference in a reconstructed room, starting at the earliest frame that passes a static reset check. A trial can therefore begin after the first video frame. Our primary success rate (SR) measures anchor and object tracking through the end of that reference. Across the six-task corpus, the tracking, contact-safe, and gait-stable rates are $76.7\%$, $73.6\%$, and $46.3\%$, respectively.

\paragraph{Reconstruction and physical fidelity.}
Monocular observations leave scale, occluded contact, and depth ambiguous. Shared calibration, human-height priors, and agent judgments can introduce correlated errors. On InterCap, two categories account for much of the improvement in mean object error, and our body pose error and mean penetration volume exceed those of CARI4D-Wild. Kinematic balance margins do not capture all external contact forces. Deep pickups and lateral pulls remain difficult in simulation.

\paragraph{Simulation and transfer.}
We evaluate one humanoid model, the AgiBot A3 Ultra, in MuJoCo-Warp. The actor receives simulated object pose, velocity, and contact information. Hardware experiments would require onboard estimates of these quantities, actuator identification, and checks of friction, passive finger compliance, sensing delay, and contact forces.

\clearpage
\section{Agent Token Usage per Video Clip}
\label{app:tokens}

Table~\ref{tab:agent_tokens} reports the token usage of the original pipeline when a single model handles the agent calls throughout a run. The unit of analysis is one source video clip. Each clip can involve many model calls during reconstruction, inspection, and revision. The counts below refer to agent tokens per clip, independently of the number of simulated rollouts.

\begin{table}[H]
  \centering
  \caption{\textbf{Per-clip token usage for single-model runs.} Input and output counts are approximate and expressed in millions of tokens (M). The full pipeline includes Phase~II. Cache hit rates are available for Phase~II only.}
  \label{tab:agent_tokens}
  \renewcommand{\arraystretch}{1.25}
  \setlength{\tabcolsep}{3pt}
  \begin{tabular*}{\textwidth}{@{\extracolsep{\fill}}lclrrrr@{}}
    \toprule
    \textbf{Model} & \textbf{Clips} & \textbf{Scope} & \textbf{Total input} & \textbf{Cache hit rate} & \textbf{Uncached input} & \textbf{Output} \\
    \midrule
    \multirow{2}{*}{6.2 Sol Max} & \multirow{2}{*}{44} & Phase~II & 127 & $98.3\%$ & 2.2 & 0.31 \\
      & & \textbf{Full pipeline} & \textbf{142} & --- & \textbf{2.9} & \textbf{0.41} \\
    \midrule
    \multirow{2}{*}{Neon (\texttt{xhigh})} & \multirow{2}{*}{8} & Phase~II & 87 & $96.6\%$ & 3.0 & 1.07 \\
      & & \textbf{Full pipeline} & \textbf{95--104} & --- & \textbf{3.5--4.3} & \textbf{1.3--1.5} \\
    \bottomrule
  \end{tabular*}
\end{table}

\paragraph{Measured clips.}
The $44$ clips processed with 6.2 Sol Max cover the hinged closet door (Task~5) and a blind comparison. The $8$ clips processed with Neon at \texttt{xhigh} cover the blind comparison and early carton-carrying and floor-mopping runs. The two samples differ in size and task mix, so differences between rows cannot be attributed to the model alone.

\paragraph{Scope of the counts.}
Phase~I prepares shared assets for a room, while Phase~II refines the human and object trajectories for each video (Appendix~\ref{app:metahuman}). The Phase~II rows isolate this per-video work. The full-pipeline rows give the overall per-clip estimates. Adding the two rows for a model would count Phase~II twice.

\paragraph{Cache accounting.}
Total input $I$ includes both cached and uncached input tokens across agent calls. If $C$ input tokens are served from cache, the token-level cache hit rate is $h=C/I$ and the uncached input is
\[
  I_{\mathrm{uncached}}=I-C=I(1-h).
\]
For example, the rounded Phase~II measurements give the following per-clip estimates in millions of tokens.
\[
\begin{aligned}
  \text{6.2 Sol Max}\qquad &127 \times (1-0.983) = 2.159 \approx 2.2,\\
  \text{Neon (\texttt{xhigh})}\qquad &87 \times (1-0.966) = 2.958 \approx 3.0.
\end{aligned}
\]
We count generated output tokens separately. The Phase~II hit rates apply only to that stage, so we report the full-pipeline input estimates directly.

\end{document}